\pdfoutput=1
\documentclass{article}

\PassOptionsToPackage{numbers,compress}{natbib}
\usepackage[eandd,final]{neurips_2026}
\renewcommand{\acksection}{\section*{Acknowledgments}}

\usepackage[utf8]{inputenc}
\usepackage[T1]{fontenc}
\usepackage{hyperref}
\usepackage{url}
\usepackage{booktabs}
\usepackage{amsmath}
\usepackage{amsfonts}
\usepackage{nicefrac}
\usepackage{microtype}
\usepackage{xcolor}
\usepackage{graphicx}
\usepackage{array}
\usepackage{multirow}
\usepackage{enumitem}
\usepackage{wrapfig}
\usepackage{caption}
\usepackage{subcaption}
\usepackage{algorithm}
\usepackage{algpseudocode}
\usepackage[most]{tcolorbox}
\usepackage{placeins}

\newtcolorbox{findingbox}{
    colback=gray!6,
    colframe=gray!35,
    boxrule=0.4pt,
    arc=1pt,
    left=4pt,
    right=4pt,
    top=4pt,
    bottom=4pt,
    before skip=0.6em,
    after skip=0.6em,
    fontupper=\normalsize,
}
\title{How Should We Scale Visual Generation at Test Time?\\ Depth, Breadth, and Hybrid Strategies}

\author{%
  Shantanu Jaiswal$^{1}$ \quad Mihir Prabhudesai$^{1}$ \quad Nikash Bhardwaj$^{1}$ \quad Zheyang Qin$^{1}$\\
  \textbf{Amir Zadeh$^{2}$ \quad Chuan Li$^{2}$ \quad Katerina Fragkiadaki$^{1}$ \quad Deepak Pathak$^{1}$}\\[2pt]
  \normalfont $^{1}$Carnegie Mellon University \quad $^{2}$Lambda\\
  {\hypersetup{pdfborder={0 0 0}}\url{https://tts-eval-visgen.github.io}}
}

\begin{document}

\maketitle

\begin{abstract}
Test-time scaling is increasingly used to improve visual generation, yet it remains unclear how best to select and combine scaling strategies given their tradeoffs in accuracy, latency, throughput, compute cost, and visual quality. We study this question by systematically evaluating test-time strategies including sampler-depth scaling, breadth-oriented parallel sampling, step-by-step construction, iterative refinement, and hybrid breadth--depth policies for compositional text-to-image generation. Our results show that the preferred strategy depends on prompt complexity and cost assumptions: parallel sampling remains competitive for simpler prompts and high-throughput settings, while iterative refinement becomes increasingly useful as prompts require more object, spatial, numeric, and relational bindings. Surprisingly, step-by-step generation does not consistently inherit the benefits of step-by-step reasoning in language models, since early visual decisions about field of view, layout, scale, and resolution can constrain later edits. Across fixed budgets, our proposed hybrid policies often provide the strongest accuracy--cost tradeoff through combinations of exploration, construction, and refinement. {With only an 8-step Qwen-Image-2.1-Turbo and Inkling 2 Mini, our best hybrid policy beats GPT-Image-2.6 (flare) in prompt adherence on GenEval2 and T2I-CoReBench, and matches Nano Banana 2 and Pro on the latter, at lower cost per prompt.} Finally, we show that refinement-based scaling is bottlenecked by verifier and editor reliability, and that adaptive routing can recover much of the benefit of fixed hybrid policies at lower average cost in a proof-of-concept study on Qwen-Image. Overall, we find that effective test-time scaling depends on matching the policy to the prompt and deployment bottleneck: breadth supports exploration and throughput, depth supports semantic repair, and hybrid and adaptive policies offer the strongest tradeoff when compositional correctness is the priority. Together, our findings provide practical guidance for scaling test-time compute in visual generative models.

\end{abstract}

\section{Introduction}

Given a visual prompt and a fixed test-time budget, \emph{how should a generation system allocate inference compute to maximize prompt adherence while balancing latency, throughput, cost, and visual fidelity?} Recent work has introduced a range of test-time strategies, including denoising/sampler scaling for diffusion models \citep{ma2025inference,zhang2025inference}, step-by-step construction and planning-based prompting \citep{feng2023layoutgpt,lian2023llm}, and iterative self-correction through editing and refinement pipelines \citep{meng2021sdedit,brooks2023instructpix2pix,wang2024genartist}. However, there is no unified understanding of when each strategy should be preferred, how they should be compared under common budgets, and how tradeoffs change with prompt complexity and evaluation constraints.

For instance, \emph{breadth-oriented} parallel sampling with verifier-based selection provides a simple and highly parallelizable way to improve outputs by exploring diverse candidates. Yet as prompts become more complex, requiring more object, attribute, and relational bindings, the probability that any single sample satisfies all constraints can fall sharply, making best-of-\(N\) sampling increasingly inefficient and sometimes even inadequate. In contrast, \emph{depth-oriented} strategies spend compute sequentially: additional denoising can improve a single trajectory, step-by-step construction can decompose a prompt into simpler subgoals, and iterative refinement can verify and correct errors after observing an initial output. These strategies can better target compositional failures, but they introduce different costs: longer critical paths, reduced exploration/diversity, greater dependence on verifiers and correction models, and possible visual quality degradation from repeated edits.

\begin{figure}[t]
    \centering
    \includegraphics[width=0.98\linewidth,trim=3 8.5 3 3,clip]{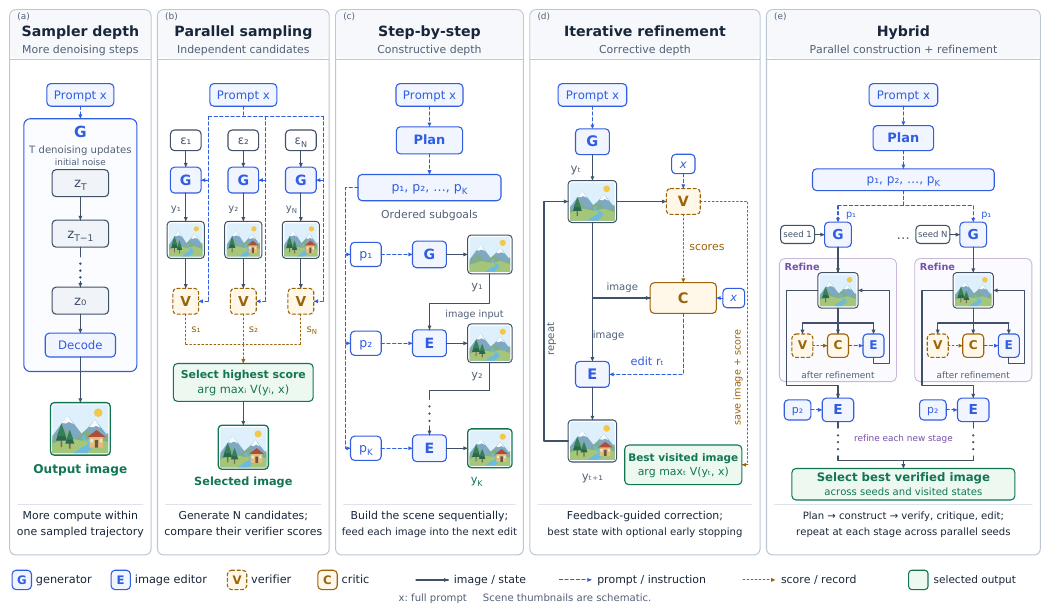}
    \caption{
    \textbf{Different test-time scaling strategies for visual generation under a given compute budget.}
    Compute can be allocated to more denoising steps, parallel seed generation with verifier selection, progressive step-by-step generation, iterative refinement, or hybrid depth--breadth policies. These choices trade off prompt adherence, latency, verifier/editor dependence, and visual quality.
    }
    \label{fig:scaling-policies}
\end{figure}

Hence, in this paper, we study test-time scaling for compositional image generation as a \textbf{compute-allocation problem}. We ask two linked questions: (i) \emph{how should strategies that spend compute differently be evaluated beyond prompt adherence}, accounting for practical factors such as latency, throughput, cost, and visual fidelity; and (ii) \emph{how should a system effectively allocate test-time compute} for a given prompt, budget, and evaluation objective? This perspective follows recent compute-optimal analyses of test-time scaling in LLM reasoning \citep{snell2024scaling,brown2024large}, where the best allocation between parallel search and sequential revision depends on problem difficulty. In image generation, the analogous allocation problem is richer: compute can be spent to increase sampler/denoising computation, broaden the candidate set, decompose the prompt into planned construction steps, or refine an initial image through feedback and editing. Our focus on compositional generation is also motivated by recent benchmarks that expose failures in object binding, numeracy, spatial reasoning, and fine-grained instruction following \citep{wu2024conceptmix,huang2023t2i,wei2025tiif}.

To address these questions, we evaluate prominent test-time scaling strategies, illustrated in Figure~\ref{fig:scaling-policies}. These include: \emph{sampler-depth scaling}, which spends compute within a single generation trajectory by increasing denoising iterations \citep{ma2025inference,zhang2025inference}; \emph{breadth-oriented scaling}, which generates multiple independent candidates and uses a verifier to select among them; \emph{step-by-step generation}, which uses a planner to decompose the prompt into sub-prompts and construct the scene progressively \citep{feng2023layoutgpt,lian2023llm}; \emph{iterative refinement}, which first samples a complete output and then uses a verifier, refiner, and editor to repair detected failures \citep{meng2021sdedit,brooks2023instructpix2pix,wang2024genartist}; and \emph{hybrid breadth--depth generation}, which combines parallel exploration with step-by-step generation and sequential correction. As detailed in App.~Table~\ref{tab:policy-tradeoffs}, these strategies allocate compute across different axes and induce different tradeoffs across prompt adherence, latency, throughput, verifier/editor dependence, and visual fidelity.

To evaluate these tradeoffs, we use \textit{compositional image generation} as our primary controlled testbed, because prompt complexity and constraint categories can be systematically varied to stress-test object, attribute, spatial, numeric, and relational binding. We examine how the preferred policy changes as constraints are placed on latency, throughput, image-generator FLOPs or generation cost, visual quality, and the strength of test-time verifiers.

Our results show that \textbf{no single test-time scaling strategy dominates} across prompts, budgets, and evaluation constraints. Breadth-oriented parallel sampling remains competitive for simpler prompts, appearance-based attributes, and high-throughput settings, but becomes sample-inefficient as compositional complexity increases and samples share the same semantic errors. Depth-oriented iterative refinement is more effective on hard prompts with intricate compositional bindings, but its gains depend on verifier and editor reliability and can come with longer latency as well as edit-induced drift. Surprisingly, \textbf{step-by-step construction does not consistently inherit the benefits of step-by-step reasoning observed in LLMs}: early visual decisions about field of view, layout, scale, and resolution can constrain later steps and lead to poorer final outputs. Hybrid breadth--depth policies often provide the strongest fixed-budget accuracy--cost tradeoff by combining parallel exploration with sequential correction and step-by-step generation across budgets and prompt complexities. {Our best hybrid policy, applied to an 8-step Qwen-Image-2.1-Turbo with Inkling 2 Mini (3.4B active) as planner, verifier, and critic, beats frontier generators in prompt adherence, including GPT-Image-2.6 (flare) on GenEval2 (82.5 vs.\ 80.2) and T2I-CoReBench (87.9 vs.\ 82.3), and matches Nano Banana 2 and Pro on T2I-CoReBench (87.9 vs.\ 88.2), at 35--71\% lower cost per prompt on rented A6000s (Sec.~\ref{sec:open-stack}).} Finally, as a deployment-oriented proof of concept, we train a \textbf{lightweight adaptive routing policy} on Qwen-Image rollouts that selects depth--breadth allocations conditioned on prompt and budget, recovering much of the benefit of expensive fixed hybrid policies at lower average cost.

\textbf{Contributions.}  (i) A matched-budget evaluation protocol across four generators and two benchmarks, covering prompt adherence, latency, throughput, compute, and visual quality, with key findings supported by human evaluation, held-out VLM judges, and paired tests. (ii) Hybrid policy designs combining parallel exploration, step-by-step construction, and iterative refinement, with diagnostics of when each strategy helps{; our best hybrid lets a small open-weight setup match or outperform proprietary generators in prompt adherence at 35--71\% lower cost per prompt}. (iii) A prompt- and budget-conditioned adaptive router that reduces image-generator compute by 18.4\% while staying within one percentage point of the fixed hybrid’s full-solve rate in a proof-of-concept study on Qwen-Image. (iv) An open, modular framework with interchangeable generators, editors, verifiers, and critics and configurable policies.

\section{Related Work}
\label{sec:related}
\vspace{-0.5em}
\paragraph{Test-time scaling strategies.}
Test-time scaling has recently been studied in both language and diffusion generation. In language models, chain-of-thought prompting, zero-shot reasoning, self-consistency, tree-search style reasoning and repeated-sampling analyses motivate the view that extra inference compute can be allocated between parallel exploration and sequential reasoning \citep{wei2022chain,kojima2022large,wang2022self,yao2023tree,madaan2023self,snell2024scaling,brown2024large}; for diffusion models, recent work studies additional denoising compute and classical search at inference time \citep{ma2025inference,zhang2025inference}. These analyses usually express test-time compute in a single unit, such as sampled tokens, candidates, or function evaluations, rather than jointly with latency and parallelism. Within visual generation, compositional control and staged generation have been explored through composable diffusion, attention guidance, layered generation and LLM-grounded prompting \citep{liu2022compositional,chefer2023attend,li2023gligen,feng2023layoutgpt,lian2023llm,yang2024mastering,wang2024divide}. Iterative editing and correction pipelines, from SDEdit and InstructPix2Pix to feedback-, reflection-, and agent-based refinement, are related to depth-oriented refinement \citep{meng2021sdedit,brooks2023instructpix2pix,zhang2024itercomp,li2025reflect,wang2024genartist,goswami2024grape,jaiswal2026iterative}. Many visual inference-time methods are studied as standalone pipelines tied to a particular generator, control mechanism, or prompting recipe. We instead compare sampler depth, breadth, constructive depth, corrective depth, and hybrid allocation model-agnostically, as alternative ways of spending test-time compute, asking not only whether a strategy helps but when it is preferable across budget, latency, and prompt-complexity regimes.
\vspace{-0.5em}
\paragraph{Evaluation of text-to-image generation models and VLM judges.}
Compositional benchmarks such as ConceptMix, T2I-CompBench, TIIF-Bench, and GenEval vary object, attribute, spatial, and instruction-following difficulty \citep{wu2024conceptmix,huang2023t2i,wei2025tiif,ghosh2023geneval}, and open video generation and editing models such as HunyuanVideo, Wan, and UniVideo point to temporal extensions, which we leave to future work \citep{kong2024hunyuanvideo,wan2025wan,wei2025univideo}. Text-to-image evaluation increasingly uses multidimensional metrics, human ratings, image-to-text or VQA-style protocols, human-feedback-aligned criteria, and model-based judges \citep{lin2024evaluating,hessel2021clipscore,wu2023human,kirstain2023pick,lee2023aligning}, which are imperfect and can disagree across alignment, quality, style, safety, and compositional categories. This matters more when the same models also serve as in-loop verifiers and critics: evaluation then becomes inseparable from control, since the judge's strengths and failure modes shape which trajectories are explored and which edits are attempted. A judge that misreads a constraint may end refinement too early or misdirect later edits. We therefore treat judge reliability as an object of analysis rather than a background assumption, and connect benchmark evaluation, human validation, and verifier reliability within a single experimental framework.

\section{Evaluation Framework for Test-Time Scaling in Visual Generation}
\label{sec:framework}
\vspace{-4pt}

We study test-time scaling for compositional visual generation as a compute-allocation problem. Given a prompt \(x\), extra inference compute can be spent inside one sampling trajectory, across independent samples, across step-by-step construction, or across iterative correction. Our goal is to define an evaluation framework to compare these test-time strategies under shared computational budgets and practical cost constraints.

\textbf{Problem setup.}
Let \(x \sim \mathcal{D}\) denote a prompt and let \(y\) denote a generated image. A test-time policy \(\pi\) takes a prompt and a maximum budget and returns a final output \(y_{\pi}(x)=\pi(x;B_{\max})\). We score the output with \(S(y,x) \in [0,1]\). Depending on the benchmark, \(S\) is a full-solve indicator, a category-level compositional score, a VLM-judge score, or a human-validated score.

Our objective is to understand the tradeoff between prompt satisfaction and test-time cost, and to identify which strategies are optimal under different test-time constraints. For any fixed test-time budget we write this as maximizing expected prompt satisfaction subject to a budget constraint:
\[
\max_{\pi \in \Pi}
\mathbb{E}_{x \sim \mathcal{D}}
\left[
S(y_{\pi}(x),x)
\right]
\quad
\text{s.t.}
\quad
C(\pi,x) \leq B_{\max}.
\]

\vspace{-6pt}
However, a single scalar budget is insufficient: two policies may use the same nominal number of generations yet differ in latency, parallel resource requirements, effective FLOPs, monetary cost, or visual drift. In practice, we care about four operating axes: computational budget, latency, throughput, and prompt complexity. We therefore characterize each strategy by
\[
\mathbf{R}(\pi,x)
=
\left(
B_{\mathrm{comp}}(\pi,x),
D_{\mathrm{seq}},
T_{\mathrm{put}}(\pi),
\kappa(x)
\right),
\]
where \(B_{\mathrm{comp}}(\pi,x)\) is the computational budget, measured by image-generator FLOPs (T2I and I2I compute) for open-weight systems or by generation cost for API-based systems, \(D_{\mathrm{seq}}\) is latency, \(T_{\mathrm{put}}(\pi)\) is throughput under a fixed concurrency budget, and \(\kappa(x)\) is prompt complexity, for example the number of compositional constraints in the prompt. In practice, we report prompt adherence as a function of these axes and use Pareto frontiers when useful. We define each cost axis in App.~\ref{app:metrics-costs}.

\vspace{-4pt}
\subsection{Test-Time Scaling Strategies}
\vspace{-2pt}

We consider five prominent strategy families. Let \(G\) be a text-to-image generator, \(E\) be a text-and-image conditioned editor, \(V\) be a VLM verifier, and \(C\) be a VLM feedback critic that proposes an edit instruction. App.~Table~\ref{tab:policy-tradeoffs} summarizes how each strategy spends compute.

\vspace{-7.5pt}\paragraph{Sampler-depth scaling.}
Sampler-depth scaling spends more compute inside one generation trajectory, e.g., by increasing the number of denoising steps \(T\). The output is \(y = G_T(x;\epsilon)\). This is the most direct axis for diffusion and flow models \citep{ma2025inference,zhang2025inference}. It is most relevant for open-weight models with exposed sampler control, including Qwen-Image and FLUX-style models \citep{wu2025qwen,esser2024scaling,blackforest2024flux,labs2025flux}.

\vspace{-7.5pt}\paragraph{Parallel sampling.}
Parallel sampling generates \(P\) independent candidates, \(y_i = G(x;\epsilon_i)\) for \(i=1,\ldots,P\), and returns the best, \(y^\star = \arg\max_i V(y_i,x)\). This policy is easy to parallelize and usually preserves native generation quality, but can fail on highly complex prompts where the base generator's pass@k is near 0. It is the repeated-sampling baseline in LLM test-time scaling \citep{snell2024scaling,brown2024large} and appears in diffusion inference-time scaling work beyond denoising-only scaling \citep{ma2025inference,zhang2025inference}.

\vspace{-7.5pt}\paragraph{Step-by-step construction.}
Similar to chain-of-thought reasoning in LLMs \citep{wei2022chain,kojima2022large}, step-by-step construction decomposes the prompt into subgoals, \((z_1,\ldots,z_K)=\mathrm{Plan}(x)\), and then builds the scene sequentially with \(y_t = E(y_{t-1},z_t)\). This is also related to visual planning and LLM-grounded generation \citep{feng2023layoutgpt,lian2023llm,wang2024divide}. It can make each step easier to generate, but it also locks in early choices about layout, scale, field of view, and style.

\vspace{-7.5pt}\paragraph{Iterative refinement.}
Iterative refinement starts from a full output \(y_0 = G(x;\epsilon)\). At step \(t\), the critic proposes an edit instruction \(r_t = C(y_t,x)\), and the editor applies it to get \(y_{t+1}=E(y_t,r_t)\). This mirrors self-correction and self-refinement in LLMs \citep{madaan2023self}, with a VLM critic and an image editor doing the correction. Unlike step-by-step construction, refinement first generates the whole scene and then fixes what is wrong; it may also stop early once the prompt is satisfied, or resample when the output is hard to fix. We adopt the design of \citep{jaiswal2026iterative}, which builds on iterative visual editing and reflection methods \citep{wang2024genartist,zhang2025let}. The final output is \(y^\star = \arg\max_{t \in \{0,\ldots,I\}} V(y_t,x)\).

\vspace{-7.5pt}\paragraph{Hybrid breadth--depth.}
Hybrid policies combine parallel sampling, step-by-step construction, and iterative refinement \citep{brown2024large,wang2024genartist,li2025reflect}. We specify variants of the hybrid design in App.~Table~\ref{tab:hybrid-terms} and report comparisons in Sec.~\ref{sec:hybrid-designs}. Our main adopted hybrid, P-IR, runs \(P\) parallel streams from \(y_0^p = G(x;\epsilon_p)\), refines each for \(I\) steps, and selects \(y^\star = \arg\max_{p,t} V(y_t^p,x)\) over all streams and states (\(B \approx P I\)). We use P-IR as it performs well at low overhead (no planner, independent streams).

\vspace{-3pt}
\subsection{Fixed and Adaptive Breadth--Depth Allocation}

For a finite candidate set of policies \(\Pi\), we define the oracle policy for prompt \(x\) and budget \(B\) as
\(\pi^\star(x,B)=\arg\max_{\pi\in\Pi:\,C(\pi,x)\leq B} S(y_\pi(x),x)\).
For hybrid policies, this reduces to selecting the best breadth--depth allocation,
\((P^\star,I^\star)=\arg\max_{P,I:\,PI\leq B} S(y_{P,I}(x),x)\),
where \(P\) is the number of parallel candidates and \(I\) is the refinement depth. This oracle is not deployable because it requires running all candidate policies, but it provides an upper bound on prompt-adaptive allocation.

To approximate this behavior, we train a lightweight router \(\rho_\theta(x,B)\rightarrow a\), initialized from Qwen3.5-2B~\cite{yang2025qwen3}, where \(a\) denotes either a policy family or a hybrid allocation \((P,I)\). For each training prompt \(x_j\) and budget \(B_j\), we assign the oracle label
\(a_j^\star=\arg\max_{a\in\mathcal{A}(B_j)} S(y_a(x_j),x_j)\),
and train the router by supervised fine-tuning with objective
\(-\sum_j \log \rho_\theta(a_j^\star\mid x_j,B_j)\).
At test time, the router predicts a single allocation from the prompt and budget, and only that policy is executed. This enables adaptive allocation without evaluating all candidates; we compare it against fixed policies.

\vspace{-4pt}
\section{Experiments and Analysis}
\label{sec:setup}
\vspace{-3pt}
\begin{figure}[!b]
    \vspace{-7pt}
    \centering
    \includegraphics[width=0.90\textwidth]{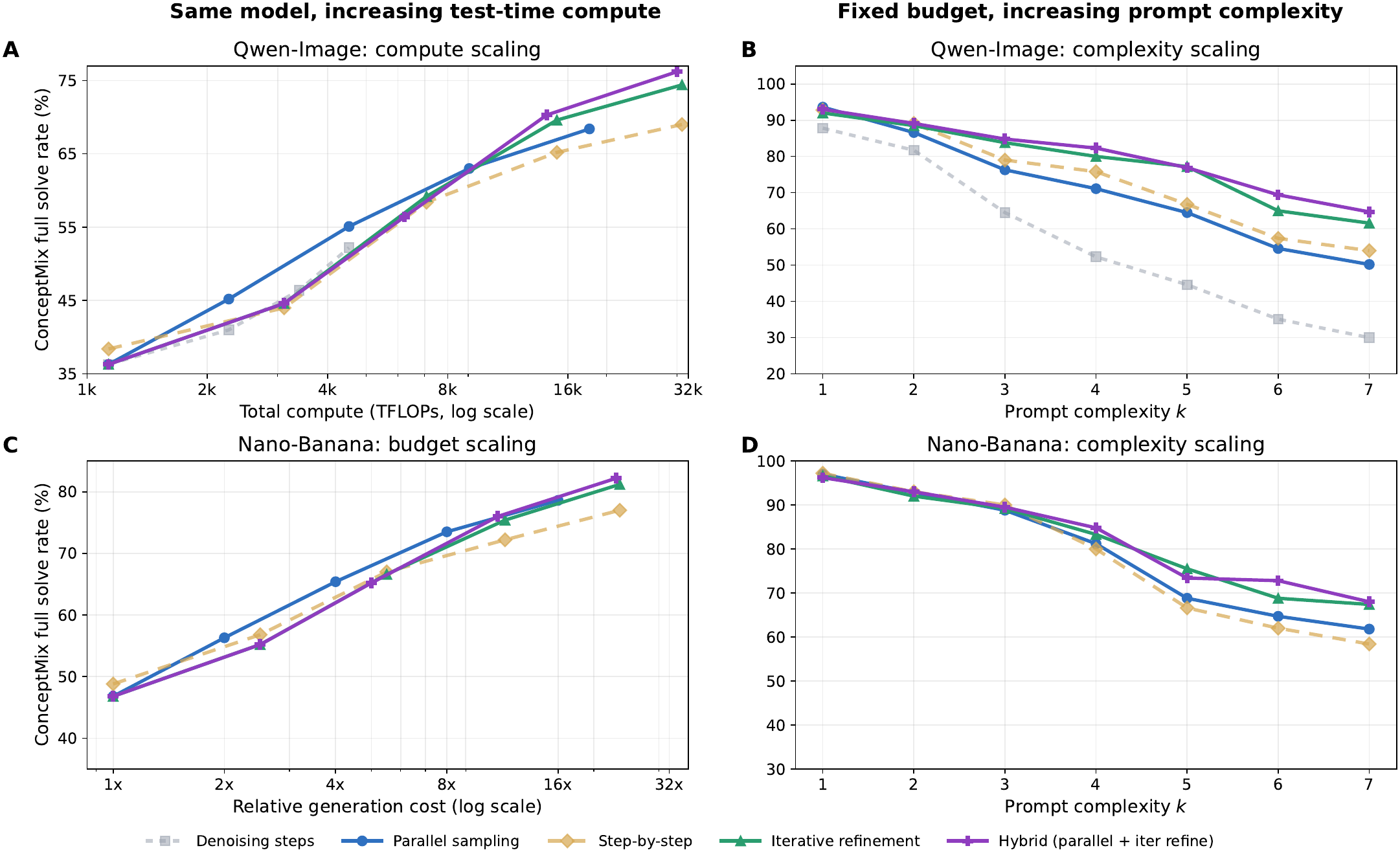}
    \vspace{-3pt}
    \caption{Comparison of test-time strategies on ConceptMix at varying computational budgets (\textbf{left}) and across prompt complexity (\textbf{right}). Parallel sampling is more effective at lower compute budgets, while hybrid strategy scales most effectively on both more complex prompts and at higher compute scales across models. See appendix fig.\ref{fig:gpt-flux-results} for GPT-Image-1.5 and Flux evaluation.
}
    \label{fig:experimental-matrix}
\end{figure}

We conduct analysis on four prominent text-to-image generative models including two open-source models (Qwen-Image \cite{wu2025qwen} and Flux-Dev\cite{labs2025flux}), and two closed-source models (NanoBanana Gemini2.5-Flash-Image and GPT-Image-1.5). For primary experiments on ConceptMix, we use Gemini-2.5-Pro as the final VLM judge and for test-time method verifier and critic, we use GPT-4o, a deliberately weaker model from a different family; on T2I-CompBench, Gemini-2.5-Pro verifies and critiques in the loop and final scores use GPT-4o, following the benchmark's MLLM-as-judge protocol~\citep{huang2025t2icompbenchpp}. In-loop questions are generated from each prompt by gpt-4o-mini (App.~\ref{app:eval-protocol}). We further conduct human evaluation as detailed in appendix to ensure verifier alignment. We perform our experiments on ConceptMix \cite{wu2024conceptmix} and T2I-CompBench \cite{huang2023t2i}, two prominent compositional image generation benchmarks testing both prompt complexity and category-specific generation capabilities.

\subsection{How do test-time strategies scale with computational budget and prompt complexity?}
\label{sec:results-main}

We first study whether improvements in compositional generation come from simply increasing test-time compute, or from allocating that compute more effectively. Figure~\ref{fig:experimental-matrix} compares denoising-step scaling, parallel sampling, step-by-step construction, iterative refinement, and hybrid parallel--iterative refinement across Qwen-Image and Nano-Banana. We evaluate two axes: scaling total compute, measured as image-generator TFLOPs for Qwen-Image and API generation cost for Nano-Banana, and robustness to increasing prompt complexity under a fixed compute budget.

\begin{figure}[t]
\centering
\includegraphics[width=\linewidth]{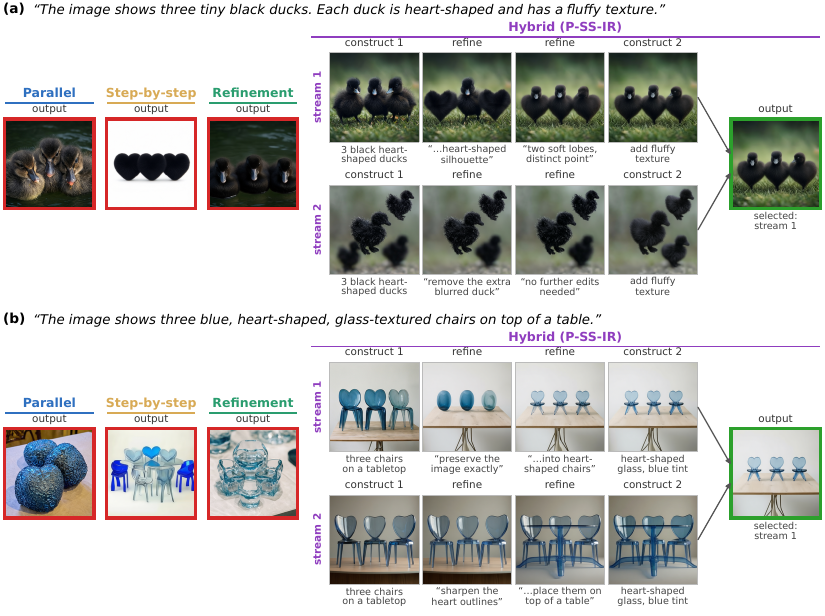}
\caption{\textbf{Hybrid success cases.} Green and red frames mark outputs that do and do not satisfy the prompt. Parallel sampling, step-by-step construction, and refinement each fail (left), while hybrid P-SS-IR (Sec.~\ref{sec:hybrid-designs}) succeeds: it runs two streams (rows) and outputs the highest-scoring state after the last construction step. In stream~1, the first construction step sets the layout, refinements correct shapes, and the second construction step adds remaining attributes. In~(b), one refinement turns the chairs into ovals and the next restores them. More failure cases: Figs.~\ref{fig:qual-parallel}, \ref{fig:qual-refinement}, and~\ref{fig:qual-sbs} (App.~\ref{app:failure-modes}).}
\label{fig:qual-hybrid}
\end{figure}

The results show that test-time scaling is strongly strategy-dependent. At low budgets, parallel sampling is a strong baseline, often outperforming sequential strategies by exploiting sample diversity. However, its gains saturate as compute increases and as prompts become more complex. Increasing denoising steps provides the weakest scaling for compositional correctness, suggesting that more sampler compute alone does not reliably fix missing objects, incorrect counts, or relation failures. Notably, step-by-step generation is also less effective at higher compositional complexity: although decomposing a prompt into simpler subgoals can help initially, the method lacks an explicit verifier or correction mechanism, and errors made in early steps can compound or constrain later generations (Fig.~\ref{fig:qual-sbs} in App.~\ref{app:failure-modes}). In contrast, iterative refinement and hybrid policies improve more consistently with budget and degrade more slowly with prompt complexity. The hybrid strategy performs best overall, indicating that compositional generation benefits from both breadth, which explores multiple candidates, and depth, which enables targeted correction of observed errors (Fig.~\ref{fig:qual-hybrid}).

\begin{figure}[h]
\centering
\includegraphics[width=0.95\textwidth]{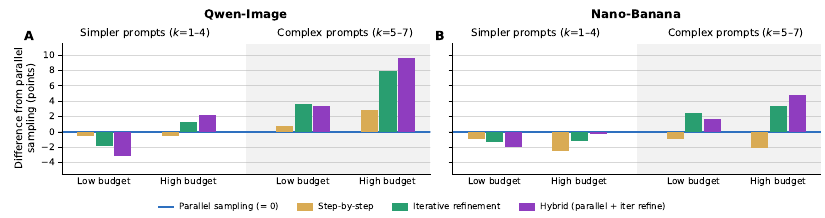}
\caption{Stratified budget $\times$ complexity on ConceptMix: each strategy's full-solve rate minus parallel sampling's, at low vs.\ high compute for simpler vs.\ complex prompts. At low compute, parallel sampling leads on simpler prompts and refinement-based strategies on complex ones; at high compute, strategies are close on simpler prompts and hybrid is strongest on complex ones.}
\label{fig:budget-complexity-main}
\end{figure}

To further understand how compute and prompt complexity interact, we stratify results along both axes (Fig.~\ref{fig:budget-complexity-main}). Parallel sampling leads on simpler prompts ($k{=}1$--$4$) at low compute, while all policies perform similarly at high compute. On complex prompts ($k{=}5$--$7$), iterative refinement and hybrid lead at low compute, and hybrid is best at high compute, clearly ahead of parallel sampling. The preferred policy thus depends on both the compute budget and prompt complexity.

Fig.~\ref{fig:qual-hybrid} shows prompts on which parallel sampling, step-by-step construction, and refinement each fail while the hybrid succeeds, and Figs.~\ref{fig:qual-parallel}, \ref{fig:qual-refinement}, and~\ref{fig:qual-sbs} (App.~\ref{app:failure-modes}) show typical failure modes of each strategy on ConceptMix prompts. All images are saved states of runs in the setting of Sec.~\ref{sec:hybrid-designs}: Qwen-Image and Qwen-Image-Edit ($512{\times}512$), $B{=}16$ image-generation calls per run, and the same planner, verifier, and critic for all strategies. Labels below an image quote, shortened, the plan step (step-by-step) or the critic request (refinement) that produced it. Red frames mark final outputs that miss at least one prompt requirement; green frames mark outputs that satisfy all of them.

\begin{findingbox}
\textbf{Finding 1.}
Test-time compute is not a single knob: under given budgets, how compute is allocated matters. Breadth (parallel sampling) is effective at low budgets, but refinement-based depth becomes increasingly important as prompts become more compositionally complex; combining both gives the strongest scaling across models.
\end{findingbox}

\subsection{When is breadth enough, and what does it still do better than depth?}

We next analyze why breadth-only sampling remains a strong method, and when it becomes inefficient. Parallel sampling improves results by exploring diverse candidates and preserving the native visual quality of the base generator. However, as prompt complexity increases, many independent samples share the same unresolved constraints, such as missing objects, incorrect counts, or failed spatial relations. This error persistence makes additional samples increasingly inefficient, making refinement-based depth and hybrid policies more effective because they can directly target observed failures.

\begin{figure*}[t]
    \centering
    \includegraphics[width=0.95\textwidth]{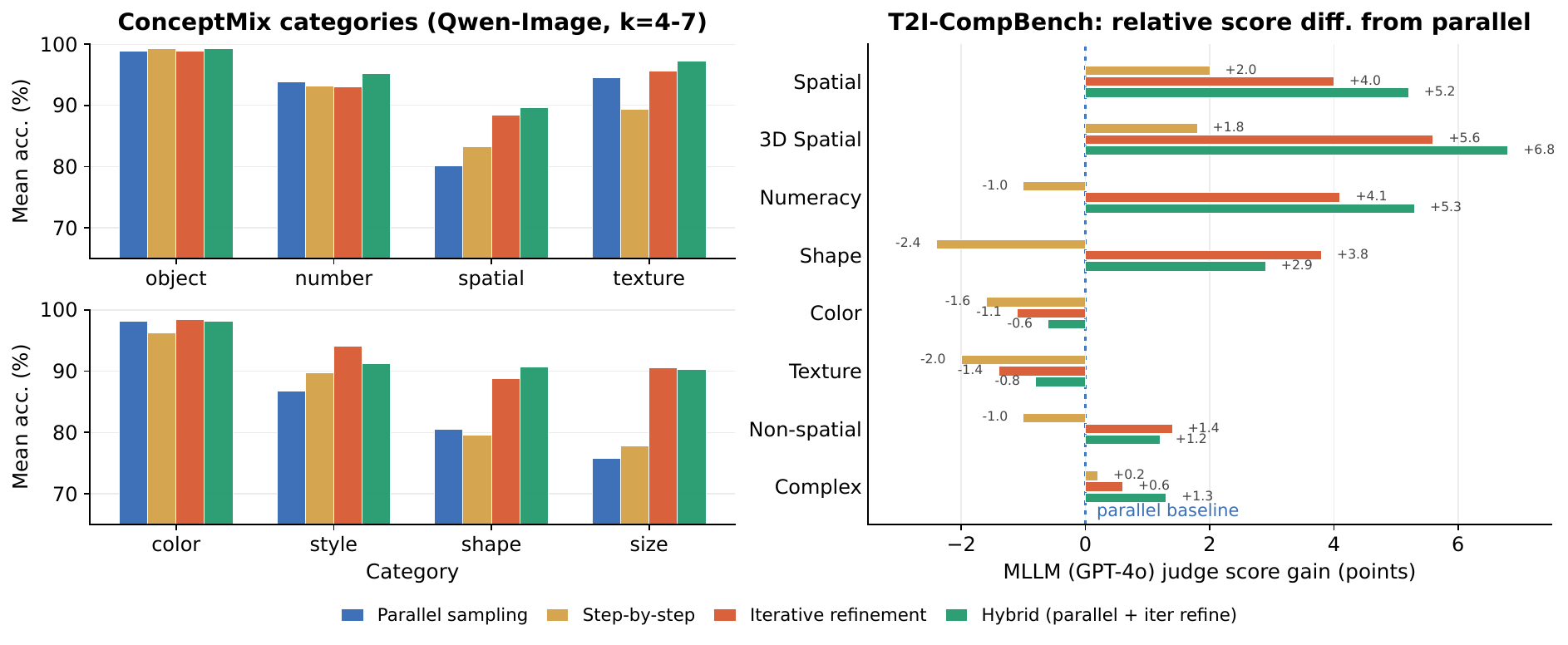}
    \caption{
    Category-wise breakdown for Qwen-Image on ConceptMix (left) and T2I-CompBench (right). Refinement-based methods achieve the strongest overall performance across most categories, with the largest gains on spatial, numeric, shape, size, and complex constraints. Parallel sampling remains competitive on simpler appearance-based categories such as color and texture.
    }
    \label{fig:experimental-matrix-2}
    \vspace{-6pt}
\end{figure*}

Figure~\ref{fig:experimental-matrix-2} shows that the benefit of depth is category-dependent. On ConceptMix, refinement-based methods achieve the strongest overall performance across most categories, with especially large gains on spatial, shape, and size constraints. On T2I-CompBench, refinement-based methods similarly improve over parallel sampling on spatial, 3D spatial, numeracy, shape, and complex categories. These are categories where failures are often semantic and structured: the model must satisfy relations, counts, or object geometry, rather than merely render an attribute.

At the same time, breadth remains competitive, and in some cases preferable, for simpler appearance-based attributes. Parallel sampling performs strongly on color and texture categories, where the base model distribution already contains many correct candidates and selecting among independent samples is often sufficient. This supports a more nuanced view: breadth is not weak, but it becomes inefficient when the same compositional errors persist across samples.

\begin{figure}[t]
\centering
\includegraphics[width=\linewidth]{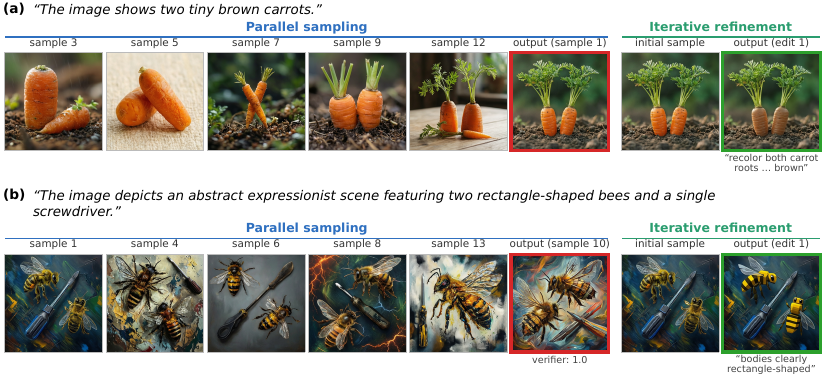}
\caption{\textbf{Parallel sampling failure cases.} Independent samples share the generator's default rendering of an object: none of the 16 samples draws brown carrots~(a) or rectangle-shaped bees~(b), so additional samples do not help. In~(b) the verifier also gives the selected sample a perfect score. One refinement edit of the first sample adds the missing attribute in both cases.}
\label{fig:qual-parallel}
\vspace{-6pt}
\end{figure}

\begin{figure*}[t]
    \centering

    \begin{subfigure}[t]{0.58\textwidth}
        \vspace{0pt}
        \centering
        \includegraphics[width=\linewidth]{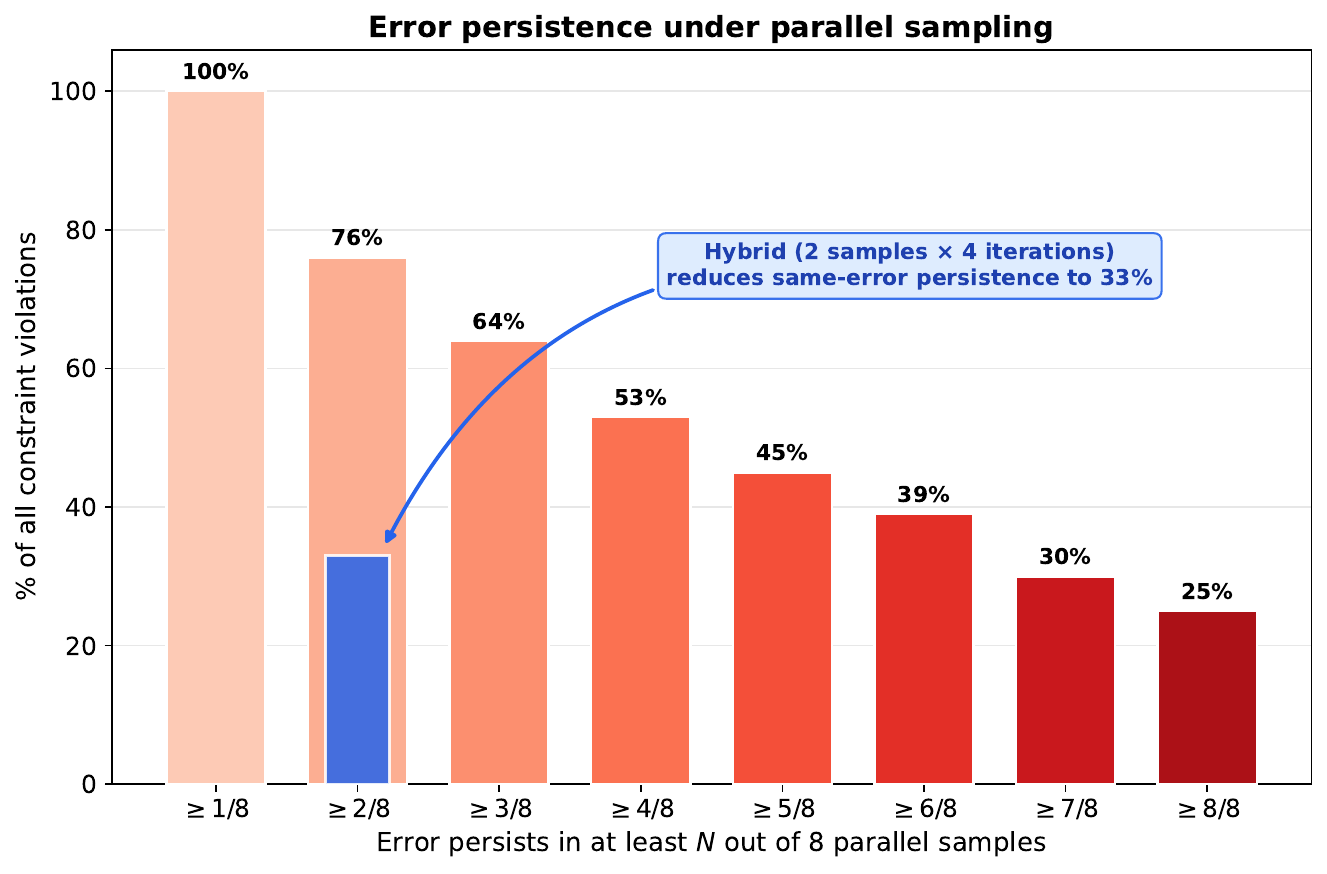}
        \caption{Error persistence under breadth-only sampling.}
        \label{fig:error-persistence-parallel}
    \end{subfigure}
    \hfill
    \begin{minipage}[t]{0.38\textwidth}
        \vspace{0pt}
        \centering

        \begin{subfigure}[t]{\linewidth}
            \vspace{0pt}
            \centering
            \includegraphics[width=\linewidth]{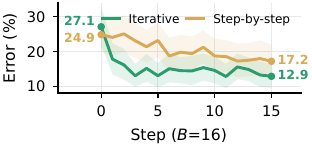}
            \caption{Error over refinement steps (\%).}
            \label{fig:iterative-vs-stepwise}
        \end{subfigure}

        \vspace{0.2em}

        \begin{subfigure}[t]{\linewidth}
            \centering
            \includegraphics[width=\linewidth]{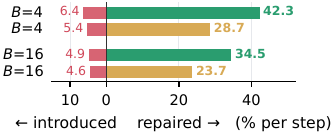}
            \caption{Per-step error flow.}
            \label{fig:error-flow}
        \end{subfigure}

    \end{minipage}

    \caption{
    Breadth and depth fail in complementary ways.
    \textbf{Left}: breadth-only sampling repeatedly produces candidates with the same unresolved constraints.
    \textbf{Right-top}: error rate per step ($B{=}4$ in App.~\ref{app:trajectory}). Step-by-step makes fewer errors initially, but iterative refinement fixes more and ends with fewer errors (12.9\% vs.\ 17.2\%).
    \textbf{Right-bottom}: per-step repair rate (failed questions fixed) and introduction rate (satisfied questions that newly fail), pooled over all steps.
    }
    \label{fig:breadth-depth-analysis}
    \vspace{-8pt}
\end{figure*}

The category breakdown suggests that breadth is sufficient when the base model already samples correct candidates, but inefficient when errors are systematic. We test this directly in Fig.~\ref{fig:error-persistence-parallel}. As shown, breadth-only sampling often produces candidates that share the same unresolved constraint violations, even across many parallel samples (see also Fig.~\ref{fig:qual-parallel}). Hybrid refinement reduces this same-error persistence by using correction steps rather than relying only on independent resampling.

\begin{wrapfigure}[6]{r}{0.40\textwidth}
    \vspace{-13pt}
    \centering
    \includegraphics[width=\linewidth]{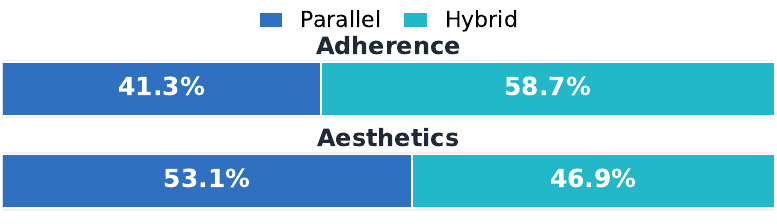}
    \vspace{-16pt}
    \caption{Human preference study.}
    \label{fig:human-preference-rates}
    \vspace{-12pt}
\end{wrapfigure}
However, breadth preserves native image quality. In human preference comparisons (Fig.~\ref{fig:human-preference-rates}; App.~\ref{app:human-evaluation}--\ref{app:human-followup}), hybrid refinement is preferred for prompt adherence and parallel sampling for aesthetics. Thus, refinement improves semantic correctness on hard prompts, but can trade off visual naturalness or introduce edit artifacts (App.~\ref{app:failure-modes}).

\begin{findingbox}
\textbf{Finding 2.}
Breadth is effective when correct samples already exist in the model distribution, especially for appearance attributes such as color and texture. However, for spatial, numeric, shape, size, and complex multi-object constraints, errors are more systematic across samples, making pure breadth sample-inefficient. Hybrid strategies are strongest because they use breadth for exploration and depth for targeted correction. Repeated edits, however, can accumulate visual drift, whereas breadth better preserves native image quality.
\end{findingbox}

\subsection{Does depth help by preventing errors or correcting them?}
\label{sec:depth-prevent-correct}

The previous analysis shows that breadth becomes inefficient when errors are systematic, while refinement can directly repair repeated failures. We next ask what kind of depth is most useful: should generation be decomposed into step-by-step construction to prevent errors, or should the model first generate a complete image and then iteratively correct observed mistakes?

To study this, we follow each verification question across steps and measure two rates: the ``repair rate'', the share of failed questions fixed at the next step, and the ``introduction rate'', the share of satisfied questions that newly fail (App.~\ref{app:trajectory}). In Figs.~\ref{fig:iterative-vs-stepwise} and~\ref{fig:error-flow}, the two strategies fail in complementary ways. Step-by-step starts with fewer errors, since each step renders a simpler partial scene. Iterative refinement starts from a full image with more errors, but because each edit targets a verifier-flagged failure, its repair rate is much higher at both budgets (34.5\% vs.\ 23.7\% per step at $B{=}16$). Introduction rates are similar and small for both, so repair decides the outcome: iterative refinement ends with fewer errors at high budget, while more of step-by-step's mistakes persist (Fig.~\ref{fig:qual-sbs} in App.~\ref{app:failure-modes}).

\begin{findingbox}
\textbf{Finding 3.}
Constructive and corrective depth provide complementary benefits. Step-by-step generation can reduce the number of initial errors by decomposing a prompt into simpler steps, but iterative refinement repairs a larger fraction of errors once they occur. Combining planned construction with verifier-guided correction gives the strongest policies we tested (Sec.~\ref{sec:hybrid-designs}).
\end{findingbox}

\subsection{How to combine parallel sampling, step-by-step construction, and iterative refinement?}
\label{sec:hybrid-designs}

\begin{figure}[t]
\centering
\includegraphics[width=0.95\textwidth]{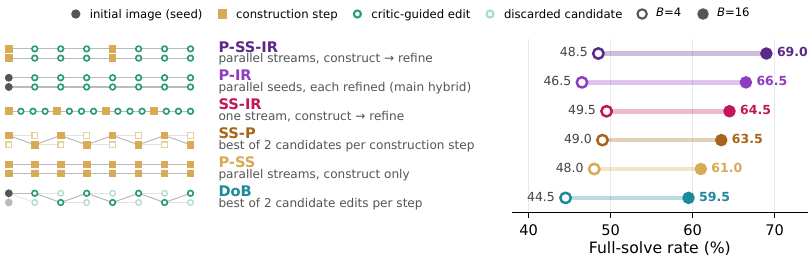}
\vspace{-8pt}
\caption{Hybrid designs under matched image-generation budgets on ConceptMix. \textbf{Left}: how each design spends its $B{=}16$ calls (one marker per call). \textbf{Right}: full-solve rate of designs at $B{=}4$ and $B{=}16$, with P-SS-IR, which combines all three mechanisms, being most competitive across budgets.}
\label{fig:hybrid-designs}
\vspace{-4pt}
\end{figure}

So far, we have seen that parallel sampling explores diverse candidates, step-by-step construction starts with fewer errors, and iterative refinement corrects the errors that remain. Now we study how best to combine these mechanisms into a hybrid strategy, and whether breadth works better as independent streams or as candidates at each step. We compare the hybrid used so far (P-IR) with five other designs (App.~Table~\ref{tab:hybrid-terms}) that combine the mechanisms differently under matched budgets.

As shown in Fig.~\ref{fig:hybrid-designs}, at $B{=}4$ the designs that use step-by-step construction perform similarly (within 1.5 points), with single-stream SS-IR slightly ahead. At $B{=}16$ the gaps widen, and P-SS-IR, which combines all three mechanisms, scores highest. Both these designs combine constructive and corrective depth, further supporting their complementary benefits. Sampling candidates at each step helps construction, with SS-P slightly ahead of P-SS. However, it does not appear to help refinement, with DoB being the weakest, likely because alternative edits of one image add less diversity than independent seeds. P-IR, our default hybrid, needs no planner and is within 3 points of the best.

\begin{findingbox}
\textbf{Finding 4.}
Combining breadth, construction, and refinement (P-SS-IR) works best at higher budgets, while at low budgets hybrid designs with step-by-step construction perform competitively. Sampling candidates at each step instead of running independent streams helps construction (SS-P), but is not effective for refinement (DoB).
\end{findingbox}

\subsection{What is the best depth--breadth allocation under practical costs?}

We next analyze which depth--breadth allocations are Pareto-optimal under different cost axes. Let \(P\) be the number of parallel candidates and \(I\) the number of refinement steps per candidate, with visual-step budget \(B=P\times I\). Pure parallel sampling corresponds to \(I=1\), pure iterative refinement to \(P=1\), and hybrids interpolate between them. Since equal budgets do not imply equal deployment cost, we compare policies by latency, image-generator FLOPs, and theoretical throughput.

\begin{figure*}[!b]
    \centering
    \includegraphics[width=0.95\textwidth]{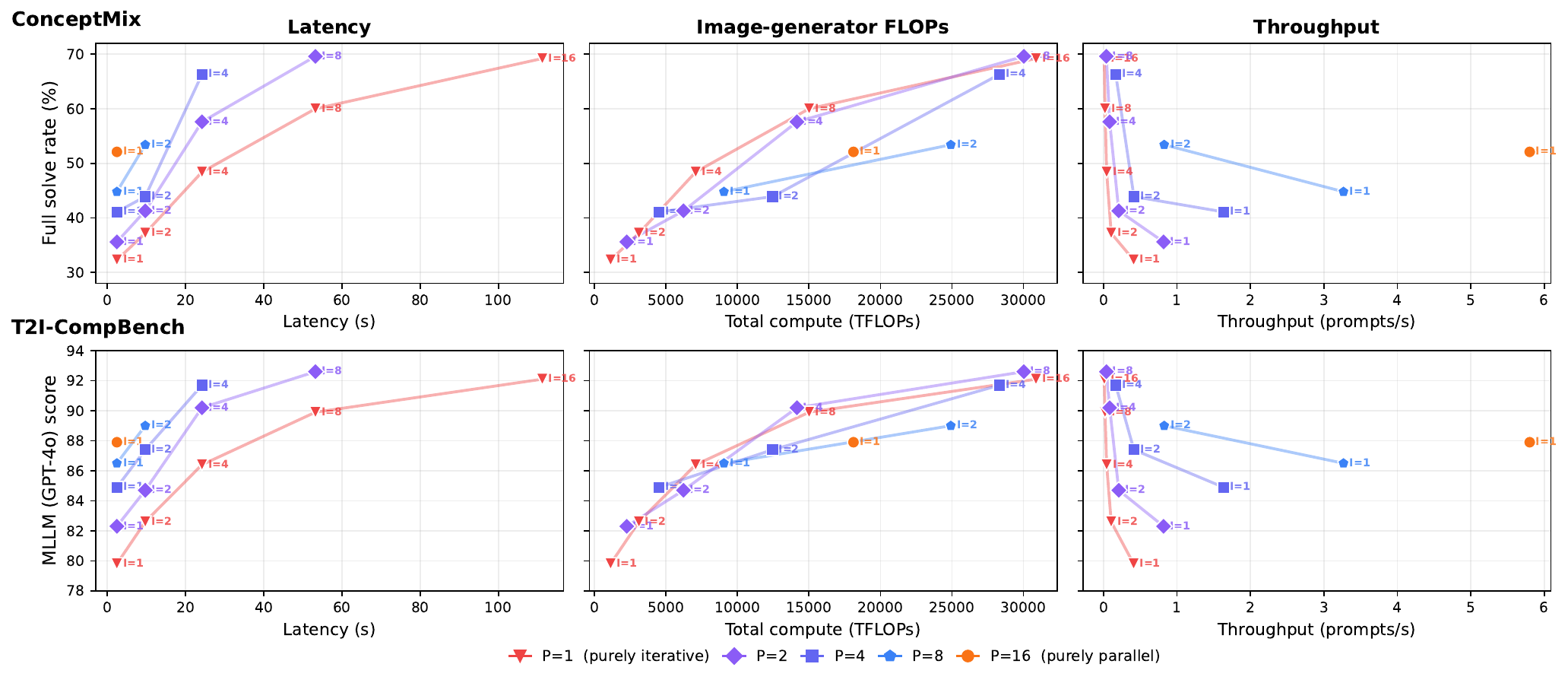}
    \caption{
Pareto analysis of depth--breadth allocations on ConceptMix and T2I-CompBench. Each point corresponds to a policy with \(P\) parallel candidates and \(I\) refinement steps. Parallel sampling gives best latency and theoretical throughput when sufficient workers are available, while iterative and hybrid policies achieve stronger image-generator FLOP-matched accuracy. Hybrid policies improve compositional correctness by combining exploration and correction, but incur more cost as I2I steps are more expensive than T2I (see also App.~\ref{app:vlm-flops} for plots with open-weight verifier/critic FLOPs).
}
    \label{fig:pareto-allocation}
    \vspace{-6pt}
\end{figure*}

Figure~\ref{fig:pareto-allocation} shows that the best allocation depends on the bottleneck. Under image-generator FLOP-matched comparison, iterative and hybrid policies are consistently stronger than pure parallel sampling. Although I2I refinement is more expensive than T2I generation in our setup---one edit costs \(1982.7\) TFLOPs compared to \(1131.9\) TFLOPs for one T2I call, or \(1.75\times\) more---refinement spends compute on correcting observed errors rather than repeatedly sampling from the same failure-prone distribution.

To account for verifier and critic FLOPs, we also add the costs of recent open-weight VLMs (Gemma~4 31B~\citep{gemma2026gemma4}, Qwen3.6-35B-A3B~\citep{qwen36_35b_a3b}) as verifier and critic in place of the closed-weight models, since they perform comparably in these roles. We find that a refinement step then costs \(1.76\)--\(1.79\times\) a parallel candidate, only slightly above the \(1.75\times\) for image compute alone, and every iterative and hybrid allocation on the image-only frontier stays on it (see App.~\ref{app:vlm-flops}, Fig.~\ref{fig:vlm_flop_sensitivity} for details).

The picture changes under latency and throughput. Parallel sampling has the shortest sequential critical path because all candidates can be generated independently, making it the fastest and highest-throughput strategy when enough parallel workers are available. This advantage shrinks when parallel resources are limited and generations must be serialized on available devices. Hybrid policies trade some of this speed for accuracy and often lie on the accuracy--compute Pareto frontier.

\begin{findingbox}
\textbf{Finding 5.}
The optimal allocation depends on the bottleneck. Parallel sampling is best for latency and theoretical throughput when enough workers are available, while iterative and hybrid policies are stronger under image-generator FLOP-matched accuracy because they directly correct systematic errors. Hybrid policies trade extra sequential edit cost for compositional correctness.
\end{findingbox}

\subsection{What limits refinement, and can adaptive policies reduce cost?}
\label{sec:refinement-limits-adaptive}

\begin{figure*}[!b]
\centering
\includegraphics[width=0.95\textwidth]{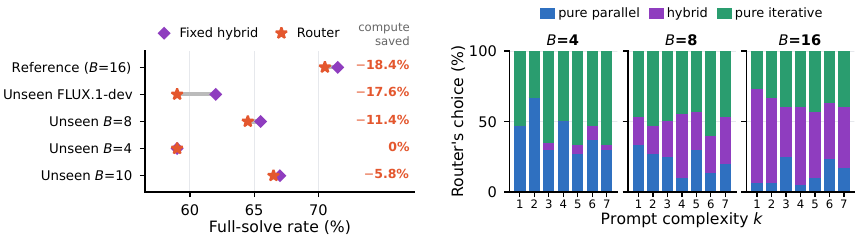}
\caption{Adaptive routing. \textbf{Left}: full-solve rate of the fixed hybrid and router in the reference setting ($B{=}16$) and under unseen transfer, with compute saved (App.~\ref{app:router-transfer}). \textbf{Right}: router choices by budget and prompt complexity: mostly pure strategies at $B{=}4$, hybrids at $B{=}16$.}
\label{fig:router}
\vspace{-6pt}
\end{figure*}

Finally, we analyze what limits refinement-based scaling and how fixed depth--breadth policies can be made more efficient. Refinement is only as effective as its components: the in-loop verifier must detect the actual failure, the critic must propose an actionable correction, and the I2I editor must appropriately apply it without breaking constraints that are already satisfied.

\begin{figure}[t]
\centering
\includegraphics[width=\linewidth]{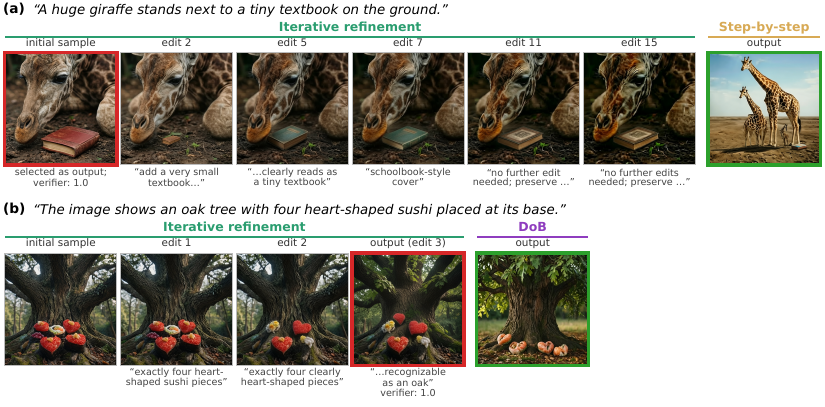}
\caption{\textbf{Iterative refinement failure cases.} (a)~The initial sample shows only the giraffe's head, yet the verifier marks it fully correct; the critic only asks to change the book, never the giraffe, so it stays the output. (b)~Asked for exactly four heart-shaped sushi pieces (the initial sample has two more), edit~2 removes the extras but also two hearts, and edit~3, asked to change only the tree, adds a third heart, which the verifier accepts. Rightmost: another strategy's correct output.}
\label{fig:qual-refinement}
\end{figure}

We first ask how much refinement relies on a strong proprietary VLM as verifier and feedback critic. We find selected open-weight VLMs such as Gemma~4 31B and Qwen3.6-35B-A3B perform comparably to GPT-4o in the loop, while weaker ones such as Qwen3-VL-8B can degrade performance (App.~\ref{app:vlm-flops}). Further, when used as judges, open-weight VLMs nearly match human--human agreement, on par with proprietary judges such as Gemini-2.5-Pro and GPT-5.6-Sol (App.~\ref{app:judge-validation}). However, refinement is still limited by the reliability of diagnosis and editing: the verifier can miss a violation (Fig.~\ref{fig:failure1}), and the editor can fail a correct instruction (Fig.~\ref{fig:failure2}) or break already-satisfied constraints. These failure modes help explain why pure refinement can saturate or even regress (Fig.~\ref{fig:qual-refinement}).

Next, we turn to adaptive policies. A fixed hybrid policy spends the same budget on every prompt, leading to redundant compute on easy prompts that need little refinement. As a deployment-oriented proof of concept, we instead train a lightweight router that picks an appropriate depth--breadth allocation conditioned on the prompt and budget. As shown in Fig.~\ref{fig:router} (left), the router stays within 1 point of the fixed hybrid with 18.4\% less compute, and loses little under transfer to unseen budgets or a held-out generator (App.~\ref{app:router-transfer}). We note that this is not a universal router; training it at larger scale and with reinforcement learning would likely yield larger and more transferable gains.

\begin{findingbox}
\textbf{Finding 6.}
Refinement-based scaling is component-bottlenecked and prompt-dependent. Selected open-weight VLMs perform comparably to proprietary ones, but gains are limited by diagnosis errors and I2I editing failures. Adaptive allocation through a trained router reduces unnecessary refinement by using depth selectively, maintaining accuracy while improving cost and throughput.
\end{findingbox}

\subsection{\texorpdfstring{{Can test-time scaling make a small open model competitive with frontier generators?}}{Can test-time scaling make a small open model competitive with frontier generators?}}
\label{sec:open-stack}

\leavevmode{We now apply our strongest hybrid policy, P-SS-IR (Sec.~\ref{sec:hybrid-designs}), to a small, fast open-weight setup and compare it with current proprietary generators on two recent benchmarks: GenEval2~\citep{kamath2025geneval} (800 prompts of 3--10 atoms) and T2I-CoReBench~\citep{li2026easier} (1,080 prompts over 4 composition and 8 reasoning dimensions). Qwen-Image-2.1-Turbo~\citep{qwen2026image21}, an 8-step model, generates and edits, and Inkling 2 Mini~\citep{tml2026inkling2mini}, a multimodal LLM with 3.4B active parameters, writes a yes/no checklist from the prompt and acts as planner, verifier, and critic. Note that the benchmarks' own questions and judges are never used in the loop. Scores follow each benchmark's official protocol, and cost is rented A6000 GPU time at \$0.65 per GPU-hour, the mean cloud rental price (App.~\ref{app:open-stack}).

\begin{figure*}[t]
\centering
\includegraphics[width=\textwidth]{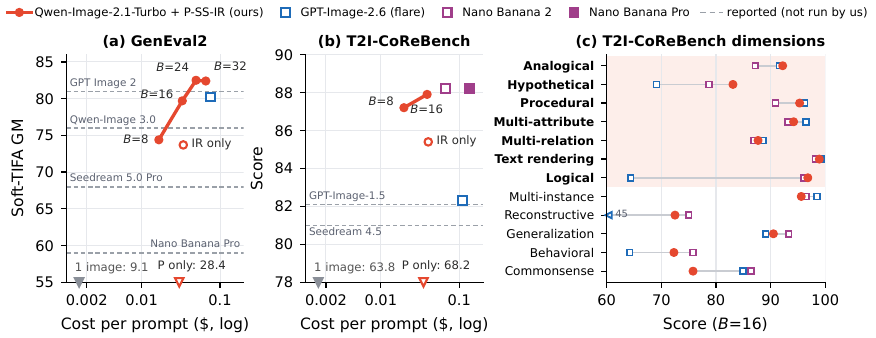}
\caption{\textbf{A small open-weight setup with our hybrid policy (P-SS-IR) vs.\ proprietary generators.} \textbf{(a)}~GenEval2: at $B{=}24$, P-SS-IR surpasses GPT-Image-2.6 (flare) at 35\% lower cost per prompt, and all reported scores. \textbf{(b)}~T2I-CoReBench: at $B{=}16$, it matches Nano Banana 2 and Pro at 42\% and 71\% lower cost; scaling to $B{=}24$ adds little (Sec.~\ref{sec:open-stack}). In (a, b), dashed lines are reported scores of models we did not run; hollow points are parallel sampling only (P) and refinement only (IR) at $B{=}16$ on balanced 240-prompt subsets, where P-SS-IR scores 83.8 and 87.1 (Table~\ref{tab:open-stack-abl}). \textbf{(c)}~T2I-CoReBench per dimension at $B{=}16$; P-SS-IR beats Nano Banana 2 on the bold dimensions.}
\label{fig:open-stack-cost}
\end{figure*}

On GenEval2 (Fig.~\ref{fig:open-stack-cost}a), a single Turbo image rarely satisfies every atom of a prompt (Soft-TIFA GM score of 9.1). Applying P-SS-IR raises this to 82.5 at $B{=}24$, 2.3 points above GPT-Image-2.6 (flare) at 35\% lower cost per prompt, and above the scores reported for GPT Image 2 (81.0) and Nano Banana Pro (59.0)~\citep{nvidia2026nemotronvc}. On T2I-CoReBench (Fig.~\ref{fig:open-stack-cost}b), $B{=}16$ raises the score from 63.8 to 87.9, matching Nano Banana 2 and Pro (both 88.2) at 42\% and 71\% lower cost, and 5.6 points above GPT-Image-2.6 (flare) at 65\% lower cost. Larger budgets add little: on a 240-prompt subset, $B{=}24$ and $B{=}32$ score 88.0 and 88.1 vs.\ 87.2 at $B{=}16$. Most of this gain comes from the reasoning dimensions, where the planner and critic supply knowledge the generator lacks. P-SS-IR beats Nano Banana 2 on seven of the twelve dimensions (Fig.~\ref{fig:open-stack-cost}c), most clearly on analogical, hypothetical, and procedural reasoning, and lifts logical reasoning from 45.8 to 96.8. It trails most on commonsense reasoning. Note that the full-step Qwen-Image-2.1 performs similarly to the 8-step model, both with one image and with P-SS-IR (see App.~\ref{app:open-stack} for details). This indicates that the low single-image scores stem from the base generator's weaker reasoning, not from few-step distillation.
\par}

\begin{findingbox}
\textbf{Finding 7.}
Our best hybrid policy (P-SS-IR), applied to a small open-weight setup of an 8-step Qwen-Image-2.1-Turbo and Inkling 2 Mini (3.4B active), surpasses GPT-Image-2.6 (flare) in prompt adherence on both benchmarks and matches Nano Banana 2 and Pro on T2I-CoReBench, while costing 35--71\% less per prompt. Gains are largest on reasoning-heavy prompts, where Inkling's planning and critique supply the reasoning the base generator lacks.
\end{findingbox}

\section{Conclusion}
We systematically evaluated test-time scaling strategies for visual generation. Our findings indicate that the optimal strategy depends on prompt complexity and deployment bottleneck. Parallel sampling is effective for simpler prompts and high throughput, iterative refinement becomes more useful as prompts grow complex, and hybrids often offer the best accuracy--cost tradeoff. {Our best hybrid policy even lets a small open-weight setup surpass GPT-Image-2.6 (flare) in prompt adherence and match Nano Banana 2 and Pro on T2I-CoReBench at 35--71\% lower cost per prompt.} Meanwhile, step-by-step construction does not consistently help, and refinement is bounded by verifier and editor reliability. Finally, we show that a deployment-oriented trained adaptive router can recover much of the hybrid benefit at lower cost by allocating compute based on the input prompt and budget.

\begin{ack}
We thank Maxwell Jones and Anurag Bagchi at CMU for helpful inputs on the paper. We are also grateful to the participants of our human evaluation studies for their time and careful annotations. We thank the reviewers for their constructive suggestions and feedback. Shantanu is supported by a Carnegie Mellon University Robotics Institute Graduate Research Assistantship.
\end{ack}

\bibliographystyle{plainnat}
\bibliography{main}

\clearpage
\appendix

\section*{Appendix}
\addcontentsline{toc}{section}{Appendix}

\section{Limitations}
\label{app:limitations}

Our conclusions are conditional on the evaluated base generators, editors, VLM critics, VLM judges, prompt distributions, and serving setup. Latency and throughput measurements are infrastructure-dependent. Some models do not expose denoising or sampler controls, limiting direct comparison with within-sample scaling. VLM judges may also be biased or category-dependent. We therefore report findings as an evaluation of test-time scaling strategies under our experimental setup, rather than claiming a universal optimal policy.

The adaptive router study is a proof of concept: the router is trained on Qwen-Image rollouts, its savings shrink at budgets it was not trained on, and we do not claim transfer to arbitrary generators, prompts, or allocation spaces. Likewise, our comparison of the six hybrid designs (Sec.~\ref{sec:hybrid-designs}) uses one generator and one benchmark, so other combinations may rank differently in other settings. Finally, we focus on image generation, since video and 3D generation still lack mature editing and verification tools; we leave them to future work.

\section{Broader Impacts}

Our work studies how to evaluate and allocate test-time compute for compositional image generation. A positive impact is that it can make comparisons between generation systems more transparent: instead of only reporting final prompt adherence, we analyze tradeoffs in latency, throughput, compute cost, visual quality, and verifier reliability. This can help researchers and practitioners better understand when additional inference compute is actually useful and when it mainly increases cost.

At the same time, improvements in prompt adherence for image generation can also make generative systems more capable, which may increase risks such as misleading synthetic content or misuse in deceptive media. Our work does not release a new image generator; it releases an evaluation framework and evaluation artifacts for studying test-time scaling. More broadly, because refinement can fail through missed verifier errors and edit-induced drift, systems that rely on it should be evaluated for these failures and for agreement with human judgments, not just accuracy, before use in high-stakes settings.

\section{Qualitative Examples and Failure Modes}
\label{app:failure-modes}

\begin{figure}[tp]
\centering
\includegraphics[width=\linewidth]{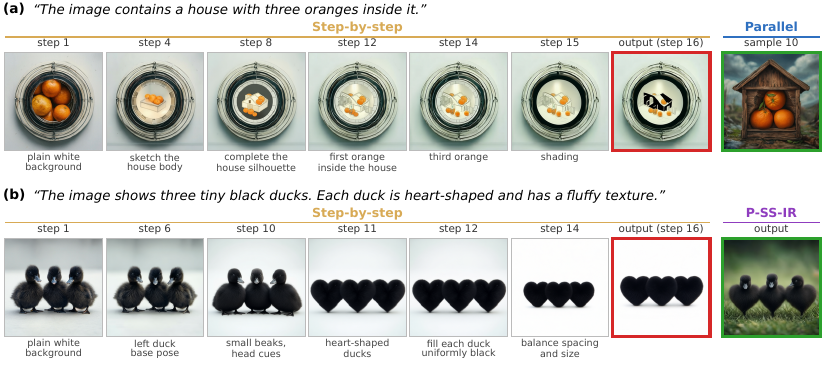}
\caption{\textbf{Step-by-step construction failure cases.} Early visual decisions constrain later steps. (a)~The first image frames the scene in a round porthole; later steps draw the house and oranges inside this frame and never produce a house containing three oranges. (b)~The step that makes the ducks heart-shaped (step~11) replaces each duck with a black heart, and the output contains no ducks. The rightmost image is an image from another strategy that satisfies the same prompt.}
\label{fig:qual-sbs}
\end{figure}

Beyond the strategy-level failures in Sec.~\ref{sec:setup}, our qualitative analysis reveals two recurring bottlenecks in the refinement loop. First, the VLM critic or verifier can produce incorrect reasoning, either missing genuine prompt violations or incorrectly flagging already-correct content. Second, even with correct feedback, the I2I editor may fail to execute the requested change or may alter unintended regions. These cases show that refinement is bottlenecked by both semantic diagnosis and edit controllability. Fig.~\ref{fig:qual-sbs} shows failure cases of step-by-step construction (Sec.~\ref{sec:depth-prevent-correct}).

\begin{figure}[tp]
\centering
\includegraphics[width=0.99\linewidth]{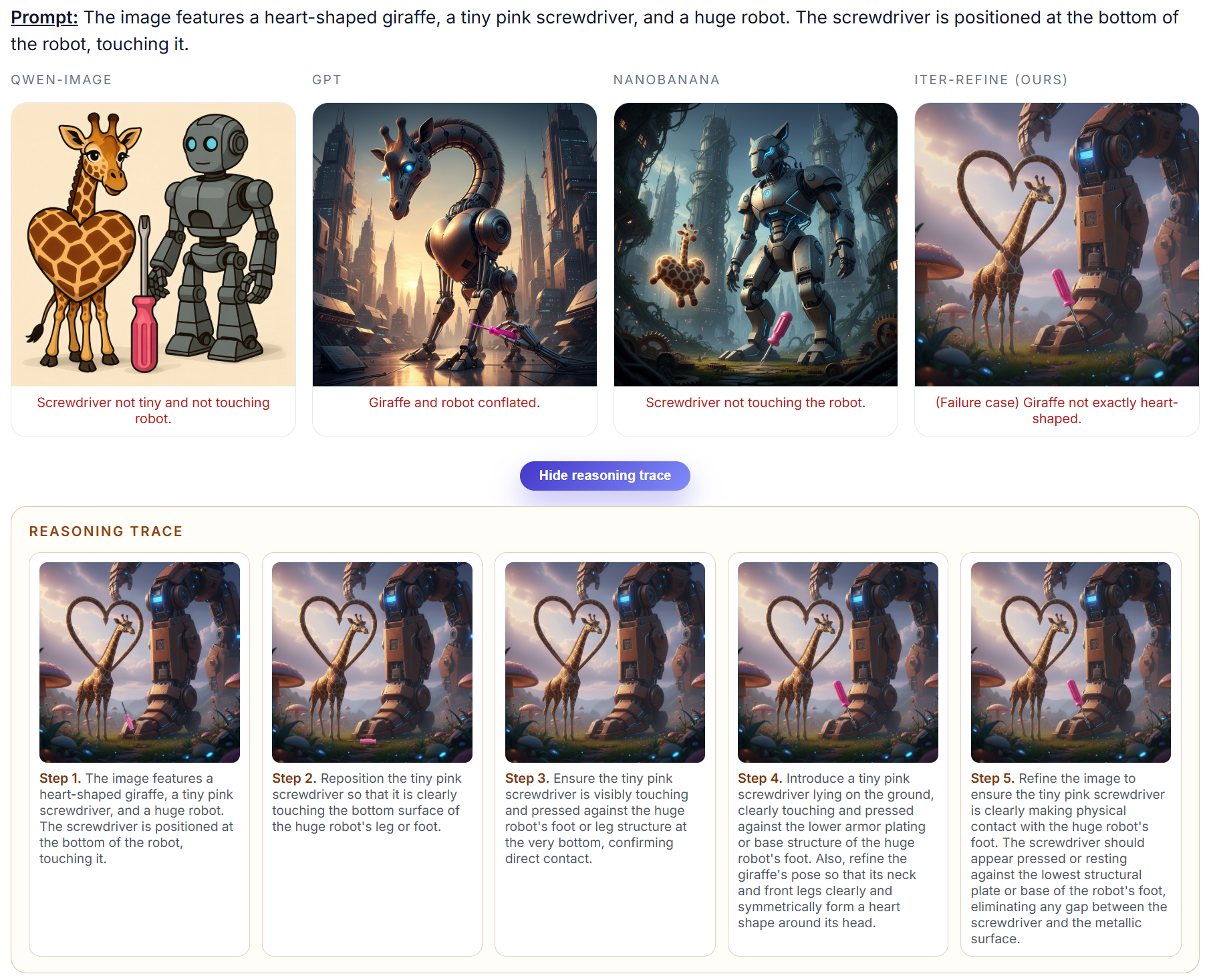}
\caption{
Verifier failure case. The refinement loop fails because the verifier does not detect that the giraffe is not heart-shaped, causing an incorrect image to be accepted or insufficiently corrected.
}
\label{fig:failure1}
\end{figure}

\begin{figure}[tp]
\centering
\includegraphics[width=0.99\linewidth]{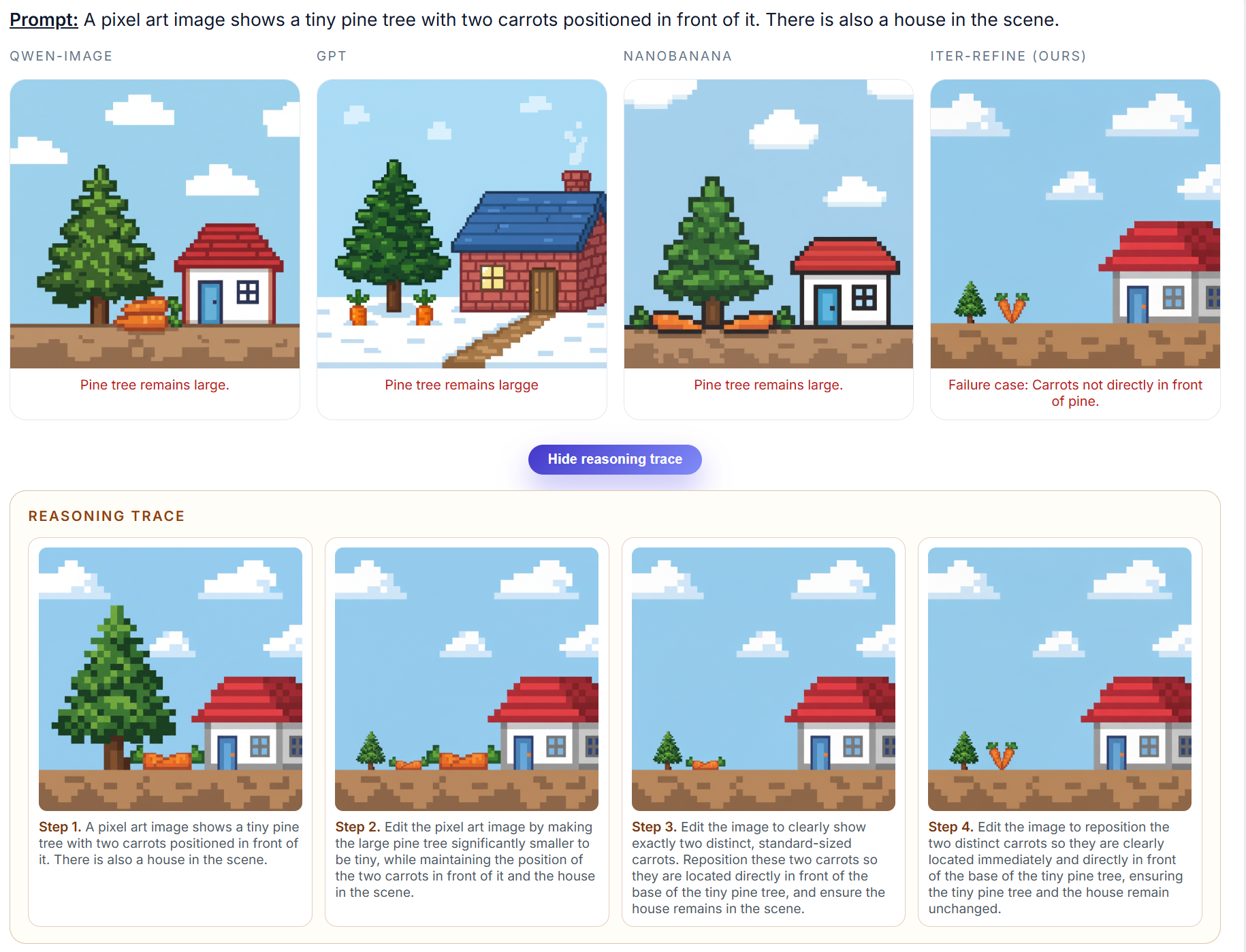}
\caption{
Editor failure case. Even with a valid correction instruction, the editor fails to add the carrot in front of the pine tree while preserving the rest of the scene.
}
\label{fig:failure2}
\end{figure}

\begin{figure}[tp]
\centering
\includegraphics[width=0.99\linewidth]{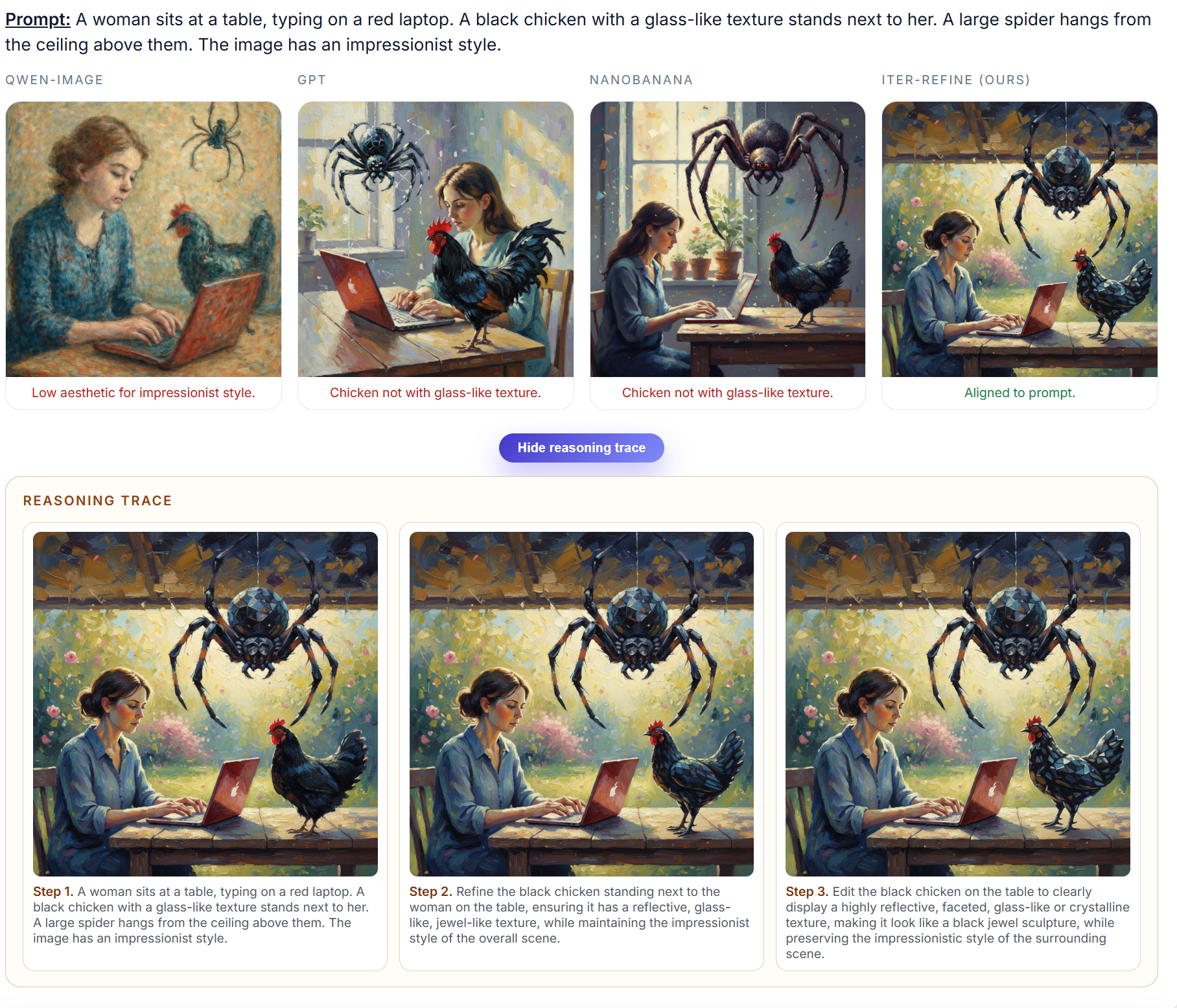}
\caption{
Successful refinement example. The model corrects the ``glass-like chicken'' constraint over successive refinement steps.
}
\label{fig:success-glass-chicken}
\end{figure}

\FloatBarrier

\begin{table}[!t]
    \centering
    \scriptsize
    \caption{
    \textbf{Tradeoffs of prominent test-time scaling strategies.}
    Each strategy spends inference compute along a different axis, inducing different accuracy, latency, throughput, and quality tradeoffs.
    }
    \label{tab:policy-tradeoffs}
    \begin{tabular}{@{}p{0.20\linewidth}p{0.27\linewidth}p{0.22\linewidth}p{0.21\linewidth}@{}}
        \toprule
        \textbf{Strategy} & \textbf{How compute is spent} & \textbf{Strengths} & \textbf{Limitations} \\
        \midrule
        Sampler depth &
        More denoising/sampling computation within one trajectory &
        Simple for open models; can improve single-sample fidelity &
        Can saturate and may not fix semantic omissions or binding errors; not available for many closed APIs \\
        \midrule
        Parallel sampling &
        Multiple independent generations followed by verifier selection &
        Highly parallelizable; explores diverse candidates; low sequential latency &
        Can fail when samples share systematic errors; verifier-dependent \\
        \midrule
        Step-by-step generation &
        Planner decomposes the prompt into sub-prompts and constructs the scene progressively &
        Reduces prompt complexity per step; analogous to step-by-step reasoning &
        Can lock in poor layout, scale, field of view, or resolution; errors can accumulate \\
        \midrule
        Iterative refinement &
        Generate a full output, verify failures, propose corrections, and edit repeatedly &
        Targets observed errors; supports variable-budget stopping &
        Sequential latency; depends on verifier, feedback agent, and editor; visual quality can drift \\
        \midrule
        Hybrid breadth--depth &
        Parallel exploration combined with sequential correction/refinement &
        Balances diversity and targeted repair; strong under fixed budgets &
        Higher system complexity; harder cost accounting; verifier/editor bottlenecks \\
        \bottomrule
    \end{tabular}
\end{table}

\section{Evaluation Metrics and Cost Axes}
\label{app:metrics-costs}

We report both output quality and practical cost.

\paragraph{Prompt adherence.}
Our main metric is prompt adherence: how well the generated output matches the input prompt. Following prior benchmark and judge-based evaluation work~\citep{huang2023t2i,wu2024conceptmix,lin2024evaluating,li2024genai}, we use multimodal LLMs as judges. We also conduct human evaluation to measure alignment between VLM judgments and human preferences.

\paragraph{Visual quality and drift.}
A policy can improve prompt adherence while degrading visual quality. We therefore report visual quality separately using human aesthetic preference and qualitative examples when relevant.

\paragraph{Computational budget.}
For open-weight systems, the compute axis reports image-generator FLOPs: the transformer FLOPs of every T2I and I2I call (512$\times$512 output and conditioning, 50 T2I and 50 I2I steps, one transformer forward per step; text encoder and VAE excluded). For API-based systems, we use generation cost. For sampler-depth scaling, cost grows with the number of denoising steps. The full system cost also includes verifier and critic calls, \(C=P\,c_{\mathrm{T2I}}+P(I{-}1)\,c_{\mathrm{I2I}}+PI\,c_{V}+P(I{-}1)\,c_{C}\); since every image is verified once under every strategy, only the critic term differs between strategies at a matched budget. We report verifier and critic FLOPs separately for open VLMs (App.~\ref{app:vlm-flops}).

\paragraph{Latency.}
We use the sequential critical path \(D_{\mathrm{seq}}\) as a latency proxy. Pure parallel sampling has a short critical path if samples run concurrently. Iterative refinement has latency that grows with refinement depth \(I\). For hybrid policies, latency is roughly proportional to \(I\) when the \(P\) streams run in parallel.

\paragraph{Throughput.}
Throughput depends on both available parallel resources and sequential depth. Breadth can have low latency when enough workers are available, but it consumes more parallel resources. Refinement uses fewer parallel streams but requires a longer sequential chain. The throughput we report is theoretical: the stream rate \(P/D_{\mathrm{seq}}\) with \(P\) concurrent workers, not measured completed prompts per second.

\paragraph{Prompt complexity.}
The relative advantage of different test-time strategies depends on prompt complexity. We therefore analyze performance as a function of the number of objects, attributes, relations, or compositional constraints in each prompt, using benchmark annotations or task-defined constraint counts when available.

\section{Test-Time Strategy Tradeoffs}
\label{app:strategy-tradeoffs}

Table~\ref{tab:policy-tradeoffs} summarizes the test-time strategies we compare: how each spends inference compute, and its main strengths and limitations. Sec.~\ref{sec:framework} defines each strategy.

\section{Implementation Details}
\label{app:implementation-details}

We provide additional implementation details for the models and tools used in our experiments. The codebase is released at \url{https://tts-eval-visgen.github.io}.

\paragraph{Image generation models.}
\begin{itemize}
    \item \textbf{Qwen-Image} and \textbf{Qwen-Image-Edit}: open-weight models obtained from the Hugging Face model hub.
    \item \textbf{Flux-Dev}: open-weight model used for additional experiments (FLUX.1-dev for generation, FLUX.1-Kontext-dev for editing).
    \item \textbf{GPT-Image-1.5}: closed-source model accessed through the official OpenAI API (\texttt{gpt-image-1.5}).
    \item \textbf{NanoBanana}: closed-source model accessed through the Google GenAI API using \texttt{gemini-2.5-flash-image-preview}.
    \item \textbf{Generation settings} (open-weight): 512$\times$512 output and edit conditioning, 50 T2I and 50 I2I denoising steps, true CFG scale 5.0 for Qwen-Image and guidance scale 3.5 (T2I) / 2.5 (I2I) for Flux-Dev, matched seed schedules across strategies.
\end{itemize}

\paragraph{Verifier, critic, and evaluator models.}
\begin{itemize}
    \item \textbf{GPT-4o}: used as the primary in-loop critic/verifier in our main experiments.
    \item \textbf{Gemini-2.5-Pro}: used as the final VLM judge for ConceptMix and used as in-loop critic/verifier for T2I-Compbench (to avoid using GPT-4o and biasing final verification).
    \item \textbf{GPT-4o evaluator}: used only for T2I-CompBench evaluation, following the MLLM-as-judge protocol of T2I-CompBench++~\citep{huang2025t2icompbenchpp}.
    \item \textbf{Gemini-2.5-Flash-Lite}: used in additional critic/verifier experiments.
    \item \textbf{Question mappers}: gpt-4o-mini (main experiments, both benchmarks), Qwen3-VL-30B-A3B (additional analyses), and GPT-5-mini (rephrased prompts) turn prompts into atomic yes/no questions (App.~\ref{app:eval-protocol}).
    \item \textbf{Router}: Qwen3.5-2B with a rank-16 LoRA (App.~\ref{app:adaptive-policy}).
    \item \textbf{Newer model variants}: we also evaluate newer VLMs, including GPT-5.4 and GPT-5.6, as in-loop verifiers and critics and as judges (App.~\ref{app:judge-validation}, \ref{app:trajectory}, and~\ref{app:messy}).
\end{itemize}

\paragraph{Step-by-step construction.} Each construction step gives the generator or editor the full prompt together with that step's plan instruction, so the first image already contains the main objects of the scene. We found empirically that this performs better than giving only the step instruction.

\section{Evaluation Protocol: Question Construction, In-Loop Verification, and Final Evaluation}
\label{app:eval-protocol}

\paragraph{Question construction.} To make the in-loop verifier benchmark-agnostic and applicable to arbitrary prompts, an LLM maps each generation prompt into atomic yes/no questions. In the main experiments, gpt-4o-mini generates them once per prompt, before generation, on both benchmarks; the loop never sees ConceptMix's own questions. In the additional analyses, questions are mapped once, offline, by Qwen3-VL-30B-A3B with the system prompt below and frozen across strategies; in the rephrased-prompt study (App.~\ref{app:messy}, run ii), GPT-5-mini maps the rewritten prompt.

\begin{tcolorbox}[title={System prompt for the question mapper}, colback=gray!5, colframe=gray!70, fontupper=\scriptsize]
You convert complex image-generation prompts into atomic yes/no verification questions.
Return only JSON with this schema: \texttt{\{"questions": ["question 1", "question 2"]\}}\\
Rules:
\begin{itemize}\setlength\itemsep{0pt}
  \item Ask about visible constraints only.
  \item Split counts, attributes, spatial relations, text, actions, and object identity into separate checks when useful.
  \item Keep every question answerable from a single image.
  \item Do not add requirements that are not in the prompt.
\end{itemize}
\end{tcolorbox}

\paragraph{In-loop verifier.} The verifier is a VLM that receives an image and its questions and answers yes or no to each; the mean over questions is the verifier score used for selection and passed to the critic. The verifier uses the same question-answering setup for every benchmark and strategy.

\begin{tcolorbox}[title={Verifier system prompt and example user prompt}, colback=gray!5, colframe=gray!70, fontupper=\scriptsize]
\textbf{System:} You are an image rater that, given an image and a list of questions, answers yes/no for each question. Format your response as:\\
\texttt{<Question1 text>: <yes/no>}\\ \texttt{<Question2 text>: <yes/no>}\\ \texttt{...}\\
\textbf{User:} \texttt{<attached image>} Is there a car? Is the car red? Are there exactly two bicycles? Are the bicycles blue? Is the car parked beside the bicycles?
\end{tcolorbox}

\paragraph{Final evaluation.} The in-loop verifier is separate from the final evaluator, and mapper-generated questions are used only inside the loop. For ConceptMix, final evaluation uses the benchmark-provided questions, answered by a separate judge (Gemini-2.5-Pro); this preserves the original protocol while the loop operates without access to them. For T2I-CompBench, we follow the GPT-4o-based MLLM-as-judge evaluation protocol of T2I-CompBench++~\citep{huang2025t2icompbenchpp}.

\section{Critic Prompting Details}
\label{app:critic-prompts}

We provide the system and user prompts used for the VLM critic during iterative refinement.

\begin{tcolorbox}[
  title={System Prompt for Critic},
  colback=gray!5,
  colframe=gray!70,
  fontupper=\scriptsize
]
You are a helpful assistant that, given a complex image generation prompt, a previously generated image, and verifier scores, generates the best next-step prompt for an image editing model.

The goal is to improve the image over multiple editing and refinement steps. The next-step prompt should either edit the previous image to improve it or add missing elements. Follow these guidelines:
\begin{itemize}
  \item Check whether the previous step worked correctly.
  \item Identify any important missing element from the full prompt.
  \item Check whether there is space for new elements. If not, ask the model to zoom out or create space.
  \item If there are errors, ask the model to fix or remove the incorrect element.
\end{itemize}

You may choose from the following actions:
\begin{enumerate}
  \item \texttt{CONTINUE}: Continue editing the most recent image.
  \item \texttt{BACKTRACK}: Return to the image before the most recent edit, and edit from there.
  \item \texttt{FRESH\_START}: Start from scratch due to major unfixable errors.
  \item \texttt{STOP}: Stop because the task is complete.
\end{enumerate}

Output your response in the following format:
\begin{verbatim}
Action: [action to be taken]
Prompt: [next step prompt]
\end{verbatim}
\end{tcolorbox}

\begin{tcolorbox}[
  title={Example User Prompt to Critic},
  colback=gray!5,
  colframe=gray!70,
  fontupper=\scriptsize
]
\textbf{Full complex prompt:}
In an abstract ink style image, a corgi stands near a large tree. Nearby, there are three tiny hills with a metallic texture.

\medskip
\textbf{Your previous step prompts were:}
\begin{itemize}
  \item Step 1: In an abstract ink style image, a corgi stands near a large tree. Nearby, there are three tiny hills with a metallic texture.
  \item Step 2: Change the texture of the three hills in the foreground to be shiny and metallic.
\end{itemize}

\medskip
\textbf{The most recently generated image had the following verifier scores:}
\begin{itemize}
  \item Does the image contain corgi?: 1
  \item Does the image contain hills?: 1
  \item Does the hill have a metallic texture?: 1
  \item Is the style of the image abstract?: 0
  \item Is the style of the image ink?: 1
  \item Is the hill tiny in size?: 1
  \item Is the number of hills exactly 3?: 1
  \item Cumulative mean binary score: 0.857
\end{itemize}

\medskip
The maximum number of editing steps is \textbf{4}.
This is \textbf{step 3} of image editing and you will have \textbf{1 step left} to complete the task.
Decide the next-step prompt accordingly.
\end{tcolorbox}

\begin{figure}[t]
\centering
\includegraphics[width=0.99\linewidth]{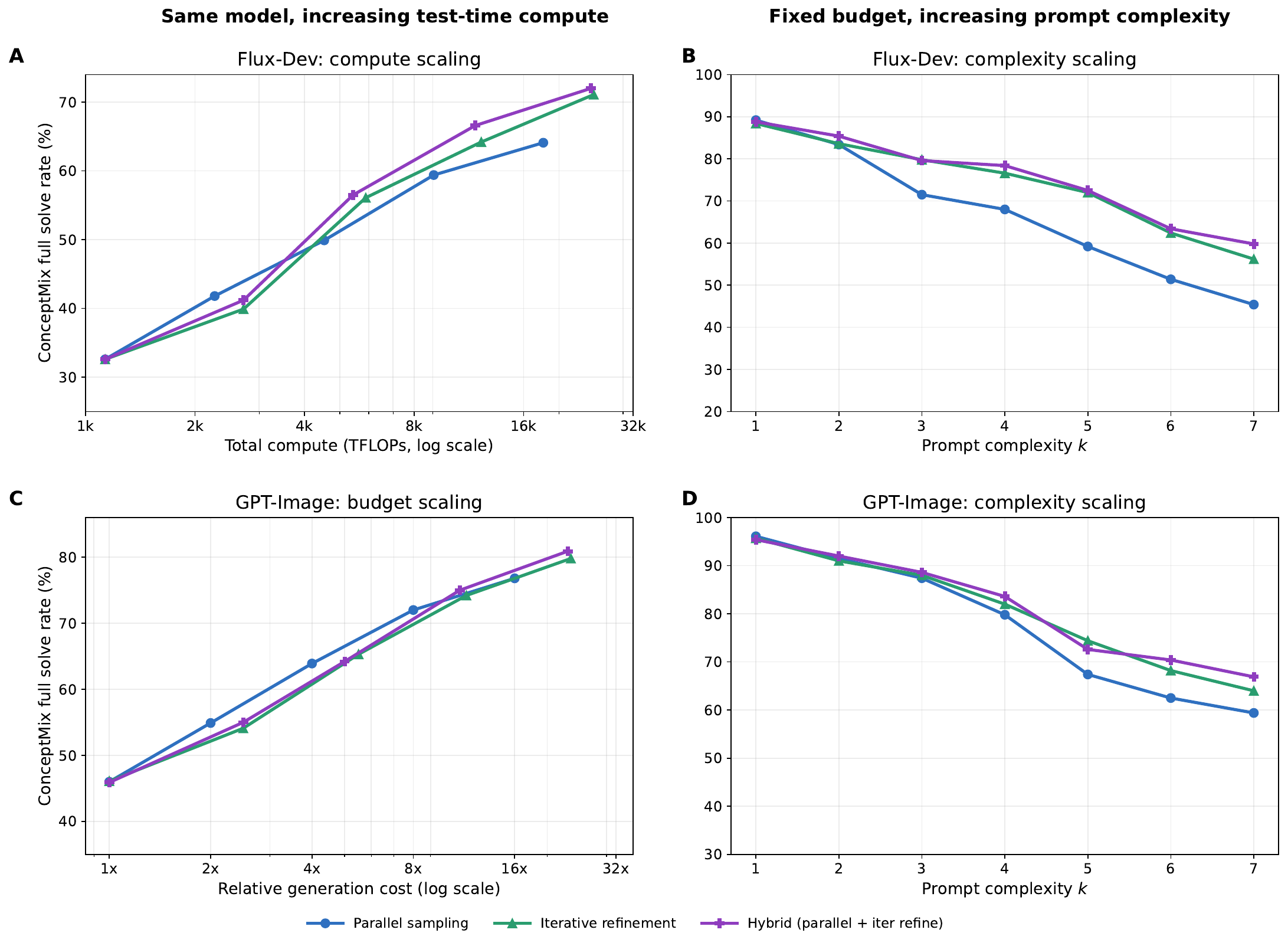}
\caption{
Results on Flux-Dev (+Kontext) and GPT-Image-1.5.
}
\label{fig:gpt-flux-results}
\end{figure}

\section{Human Evaluation}
\label{app:human-evaluation}

For human evaluation, we sample 150 ConceptMix prompts from the \(k{=}5,6,7\) groups, with 45, 50, and 55 prompts respectively. For each prompt, we generate a pair of images using Qwen under a visual-step budget of 16: a parallel best-of-\(N\) image and a hybrid (parallel + iterative refinement) image, matching Fig.~\ref{fig:human-preference-rates}. We collect responses from 71 unique participants. Each image pair is evaluated by three raters using yes/no concept, attribute, and relation questions, followed by a pairwise preference judgment. We report net solve rate, perfect solve rate, inter-annotator agreement, human--VLM agreement, and pairwise preference (Fig.~\ref{fig:human-preference-rates}).

\begin{figure}[t]
\centering
\includegraphics[width=0.90\linewidth]{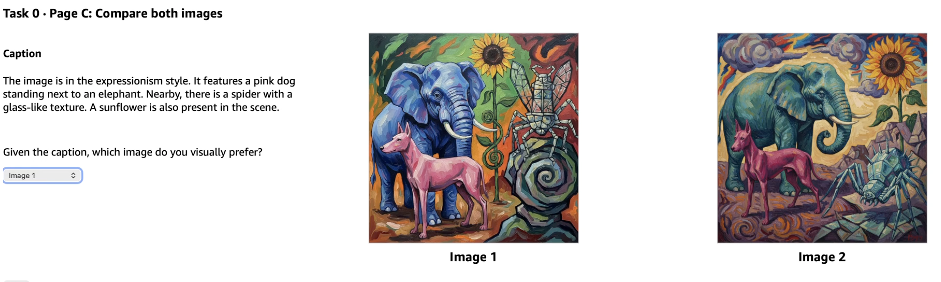}
\caption{
User interface for the pairwise preference question, showing two generated images side-by-side with the corresponding text prompt.
}
\label{fig:form_prefers}
\end{figure}

\begin{figure}[t]
\centering
\includegraphics[width=0.99\linewidth]{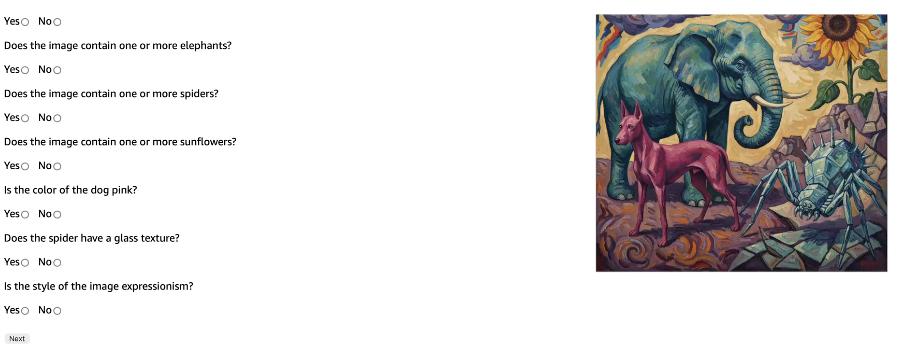}
\caption{
User interface for yes/no evaluation questions used to assess whether each concept, attribute, and relation in the prompt is correctly depicted.
}
\label{fig:form_yesno}
\end{figure}

\begin{table}[t]
    \centering
    \scriptsize
    \setlength{\tabcolsep}{4pt}
    \begin{tabular}{lccc}
    \toprule
    \textbf{Rater slot} & \textbf{Net Solve Rate} & \textbf{Images Perfect} & \textbf{Perfect Solve Rate} \\
    \midrule
    Slot 1 & 0.905 & 165/300 & 0.550 \\
    Slot 2 & 0.912 & 169/300 & 0.563 \\
    Slot 3 & 0.912 & 167/300 & 0.557 \\
    \midrule
    \textbf{Mean} & \textbf{0.910} & -- & \textbf{0.557} \\
    \bottomrule
    \end{tabular}
    \caption{
    Human evaluator solve rates by rater slot (each slot is filled by different participants across prompts). Net solve rate measures the percentage of yes/no questions marked correct; perfect solve rate measures the percentage of images for which all questions were answered correctly.
    }
    \label{tab:human_solve_rates}
\end{table}

\begin{table}[t]
    \centering
    \scriptsize
    \setlength{\tabcolsep}{4pt}
    \begin{tabular}{lccc}
    \toprule
    \textbf{Image Type} & \textbf{Agreed Images} & \textbf{Total Images} & \textbf{Percentage} \\
    \midrule
    \multicolumn{4}{c}{\textbf{Perfect Agreements}} \\
    \midrule
    Parallel & 50 & 150 & 33.3\% \\
    Hybrid & 56 & 150 & 37.3\% \\
    \bottomrule
    \end{tabular}
    \caption{
    Human agreement analysis comparing parallel sampling and hybrid refinement. Perfect agreements count images where all human evaluators agreed on all questions.
    }
    \label{tab:human_iter_agreement}
\end{table}

\section{Judge Validation and Statistical Tests}
\label{app:judge-validation}

\paragraph{Agreement with individual humans.} For each image--question item with three distinct raters, we compare every model judgment with every individual human judgment; this pooled rate is directly comparable to pairwise human--human agreement. Table~\ref{tab:judge-agreement} reports it for the in-loop models, the final ConceptMix judge, and five held-out judges from model families not used to generate or refine the images. Human--human Cohen's $\kappa$ is 0.38, low despite high raw agreement because most answers are ``yes''. At the image level (an image counts as solved only if every question is satisfied), human--human agreement is 66.9\%, and agreement with individual humans for the strongest recent judges ranges from 66.1\% to 68.7\%.

\begin{table}[h]
\centering
\small
\setlength{\tabcolsep}{5pt}
\caption{Agreement (\%) of each evaluator with individual human judgments (question level, 1,712 items with three distinct raters).}
\label{tab:judge-agreement}
\begin{tabular}{@{}lc@{\hspace{18pt}}lc@{}}
\toprule
\textbf{Evaluator} & \textbf{Agr.} & \textbf{Held-out judge} & \textbf{Agr.} \\
\midrule
Human--human                  & 90.30 & Gemma~4 31B      & 89.84 \\
GPT-4o (in-loop)              & 88.64 & GLM-4.6V         & 89.41 \\
Gemini-2.5-Pro (final judge)  & 91.02 & Qwen3.6-27B      & 90.13 \\
Gemini-2.5-Flash              & 88.20 & Qwen3.6-35B-A3B  & 90.15 \\
Qwen3-VL-8B                   & 88.36 & GPT-5.6-Sol      & 90.69 \\
Qwen3-VL-32B                  & 88.57 &                  &      \\
\bottomrule
\end{tabular}
\end{table}

\paragraph{Held-out judges.} We rescore the paired parallel and hybrid outputs of the human study with five held-out judges from model families not involved in generating or refining them: GLM-4.6V~\citep{hong2025glmv}, Qwen3.6-27B, Qwen3.6-35B-A3B, Gemma~4 31B, and GPT-5.6-Sol. Every judge preserves the advantage of the hybrid over parallel sampling: it improves constraint satisfaction by 3.66--5.93 points and full-solve rate by 10.19--16.67 points, and every paired prompt-bootstrap 95\% CI excludes zero. The judge changes the size of the gain but not its sign. Human labels alone give +3.49 points of constraint satisfaction (95\% prompt-bootstrap CI [1.92, 5.13]).

\paragraph{Paired significance tests.}
\label{app:stats}
All strategies run on the same prompts with matched seed schedules, so we compare them with paired prompt-level tests: 95\% paired-bootstrap confidence intervals and Holm correction over the 12 strategy-versus-parallel comparisons across four budgets. These tests use a 160-prompt ConceptMix budget sweep on Qwen-Image (2,560 scored runs), with Qwen3-VL-30B-A3B as in-loop model and scorer. At $B{=}16$, hybrid improves over parallel sampling by +4.46 points of constraint satisfaction (95\% CI [2.39, 6.81], Holm-adjusted $p{=}0.00036$) and +13.13 points of full-solve rate ([6.25, 20.00], $p{=}0.0061$).

\section{Follow-up Human Study}
\label{app:human-followup}

To extend the human validation beyond one generator, budget, and pair of strategies, we ran a second study on 50 comparison tasks from the same prompt pool, with two independent crowdsourced raters per task, covering different budgets, additional test-time strategies, and a second image generator (Table~\ref{tab:human-followup}). Question-level human--human agreement is 89.6\% (vs.\ 90.3\% in the main study), and human--VLM agreement is 89.1\% for GPT-5.6-Sol and 88.5\% for Gemma~4 31B. Preferences are tied between hybrid and parallel at $B{=}4$, and at $B{=}16$ favor iterative refinement over parallel and step-by-step, and hybrid over iterative refinement. On Nano-Banana, hybrid is also preferred over parallel, consistent with the corresponding Qwen-Image comparison in the main study.

\begin{table}[h]
\centering
\small
\caption{Pairwise human preference (\%) in the follow-up study.}
\label{tab:human-followup}
\begin{tabular}{@{}llcc@{}}
\toprule
\textbf{Generator, budget} & \textbf{Comparison (A vs.\ B)} & \textbf{A} & \textbf{B} \\
\midrule
Qwen-Image, $B{=}4$   & Hybrid vs.\ Parallel        & 50.0 & 50.0 \\
Qwen-Image, $B{=}16$  & Iterative vs.\ Parallel     & 59.1 & 40.9 \\
Qwen-Image, $B{=}16$  & Step-by-step vs.\ Iterative & 36.4 & 63.6 \\
Qwen-Image, $B{=}16$  & Hybrid vs.\ Iterative       & 63.6 & 36.4 \\
Nano-Banana, $B{=}16$ & Hybrid vs.\ Parallel        & 65.0 & 35.0 \\
\bottomrule
\end{tabular}
\end{table}

\section{Adaptive Allocation Policy}
\label{app:adaptive-policy}

We train the adaptive allocation policy as a lightweight router that maps a prompt and a maximum budget \(B\) to one of nine allocations: pure iterative refinement at \(B{=}4\), 8, and 16, and hybrids with \(P\) parallel streams of \(I\) images each (\(PI\) visual calls) at \((P,I){=}(2,2)\), \((2,4)\), \((4,2)\), \((2,8)\), \((4,4)\), and \((8,2)\). The router scores every allocation whose budget does not exceed \(B\). The target label for a prompt and budget is the cheapest allocation whose observed score is within \(0.01\) of the best.

\begin{table}[t]
\centering
\scriptsize
\setlength{\tabcolsep}{6pt}
\begin{tabular}{ll}
\toprule
\textbf{Adaptive policy setting} & \textbf{Value} \\
\midrule
Base model & Qwen3.5-2B with a nine-way classification head \\
Training library & PyTorch, Transformers, PEFT \\
Hardware / precision & Single GPU; bf16 autocast \\
Finetuning mode & LoRA only; base model frozen \\
LoRA config & \(r{=}16\), \(\alpha{=}16\), dropout \(0.05\) (16.8M trainable parameters) \\
Target modules & Attention Q/K/V/O, linear-attention input/output projections, MLP gate/up/down \\
Input / output & Prompt + budget \(B\) \(\rightarrow\) one score per allocation; allocations above \(B\) masked \\
Loss & \(0.85\,\times\) cross-entropy on the target + \(0.15\,\times\) weighted pairwise ranking loss \\
\bottomrule
\end{tabular}
\caption{Core setup for training the adaptive allocation policy.}
\label{tab:adaptive_policy_setup}
\end{table}

\begin{table}[t]
\centering
\scriptsize
\setlength{\tabcolsep}{6pt}
\begin{tabular}{ll}
\toprule
\textbf{Adaptive policy training detail} & \textbf{Value} \\
\midrule
Training prompts & \(165\) (\(105\) ConceptMix, \(60\) T2I-CompBench), all allocations rolled out at \(B{=}4\), 8, 16 \\
Validation prompts & \(55\) (\(35\) ConceptMix, \(20\) T2I-CompBench); \(165\) prompt--budget rows \\
Training rows & \(1{,}620\): \(495\) prompt--budget labels + \(1{,}125\) rows labeled with \\
 & another near-optimal allocation (at most \(150\) rows per allocation) \\
Ranking pairs & \(7{,}755\); ties within \(0.01\) prefer the cheaper allocation \\
Train budget mix & \(B4{=}204\), \(B8{=}420\), \(B16{=}996\) \\
Epochs & \(3\); epoch selected on validation solve rate and compute \\
Batch size & \(16\), grad accum. \(2\), effective batch \(32\) \\
Max sequence length & \(512\) \\
Optimizer & AdamW, weight decay \(0.01\), gradient clipping \(1.0\) \\
Learning rate / warmup & \(3{\times}10^{-4}\) and \(1{\times}10^{-4}\) (two seeds), cosine / \(0.05\) \\
Ensemble & Two seeds, weights \(0.3\)/\(0.7\), average of rank-normalized scores \\
Decision rule & Cheapest allocation within \(\epsilon{=}0.1625\) of the top ensemble score; \\
 & \(\epsilon\) calibrated at \(B{=}16\) on the validation prompts \\
\bottomrule
\end{tabular}
\caption{
Data mixture, optimization settings, and model-selection details for the adaptive allocation policy.
}
\label{tab:adaptive_policy_train}
\end{table}

\paragraph{Data and scope.} Oracle labels are computed from Qwen-Image rollouts of every candidate allocation on a mixture of ConceptMix and T2I-CompBench prompts. Train, validation, and evaluation splits are disjoint by prompt (all budget variants of a prompt stay in one split), so every evaluation prompt is unseen during training. One router is shared across the two benchmarks for Qwen-Image; it is not shared across generators. Given a prompt and a supported maximum budget, the router selects one allocation and only that allocation is executed.

\paragraph{Overhead.} The router runs once per prompt--budget pair: one forward pass of each ensemble member. A decision costs about 1.2 TFLOPs and 23\,ms (batched, one H200), i.e.\ 0.004--0.02\% of the image-generation FLOPs of the selected allocation, which is negligible.

\subsection{Router Transfer}
\label{app:router-transfer}

We test whether the router transfers beyond its training setting on 200 randomly sampled prompts (Table~\ref{tab:router-transfer}). For held-out budgets, labels at the test budget are never used: at $B{=}4$ and $B{=}8$ the router is trained and selected on $B{=}16$ labels only and its actions are restricted to the test budget at deployment, and at $B{=}10$ it is trained on $B{=}4$, 8, and 16 labels. The held-out generator uses the same router and changes only the image generator and editor. At unseen budgets, adaptive routing stays within 1 point of the fixed hybrid in full-solve rate, and within 3 points when transferred to a held-out generator (FLUX.1-dev), while saving up to 17.6\% of image-generator compute. Savings are smaller at unseen budgets and vanish at $B{=}4$, where the fixed policy is already cheap. These results support adaptive allocation as a deployment-oriented proof of concept within our framework, not as a universal router.

\begin{table}[h]
\centering
\scriptsize
\setlength{\tabcolsep}{3.5pt}
\caption{Router transfer on 200 randomly sampled prompts: full-solve rate (\%) of the fixed hybrid and the adaptive router, image-generator compute saved, and theoretical throughput speedup of the router.}
\label{tab:router-transfer}
\begin{tabular}{@{}llcccc@{}}
\toprule
\textbf{Setting} & \textbf{Evaluation} & \textbf{Fixed} & \textbf{Router} & \textbf{Saved} & \textbf{Speedup} \\
\midrule
Reference & Qwen-Image, ConceptMix, $B{=}16$ & 71.5 & 70.5 & 18.4\% & 2.1$\times$ \\
Held-out generator & Qwen-Image $\rightarrow$ FLUX.1-dev & 62.0 & 59.0 & 17.6\% & 1.9$\times$ \\
Held-out budget & unseen $B{=}8$ & 65.5 & 64.5 & 11.4\% & 1.3$\times$ \\
Held-out budget & unseen $B{=}4$ & 59.0 & 59.0 & 0.0\% & 1.0$\times$ \\
Held-out budget & unseen $B{=}10$ & 67.0 & 66.5 & 5.8\% & 1.2$\times$ \\
\bottomrule
\end{tabular}
\end{table}

\FloatBarrier
\section{Compute Accounting and Verifier/Critic FLOPs}
\label{app:vlm-flops}

\paragraph{Image-generator FLOPs.} We count transformer FLOPs per call at our generation settings: 512$\times$512 output and conditioning, 512 text tokens, 50 T2I and 50 I2I denoising steps, one transformer forward per step; text encoding, VAE work, and CFG duplication are excluded. Under this schedule the I2I/T2I ratio is the same for both open-weight model pairs (Table~\ref{tab:image-flops}). The ratio depends on the schedule (with equal step counts, FLUX gives \(1.75\times\)) and does not carry over to closed models, for which we report generation cost.

\begin{table}[h]
\centering
\small
\caption{Per-call image-generator compute (PFLOPs) at 512$\times$512 with 50 T2I / 50 I2I steps.}
\label{tab:image-flops}
\begin{tabular}{@{}lccc@{}}
\toprule
\textbf{Model pair} & \textbf{T2I} & \textbf{I2I} & \textbf{I2I/T2I} \\
\midrule
Qwen-Image / Qwen-Image-Edit      & 1.13194 & 1.98272 & 1.75162$\times$ \\
FLUX.1-dev / FLUX.1-Kontext-dev   & 1.07513 & 1.88305 & 1.75147$\times$ \\
\bottomrule
\end{tabular}
\end{table}

\begin{figure*}[h]
  \centering
  \includegraphics[width=\textwidth]{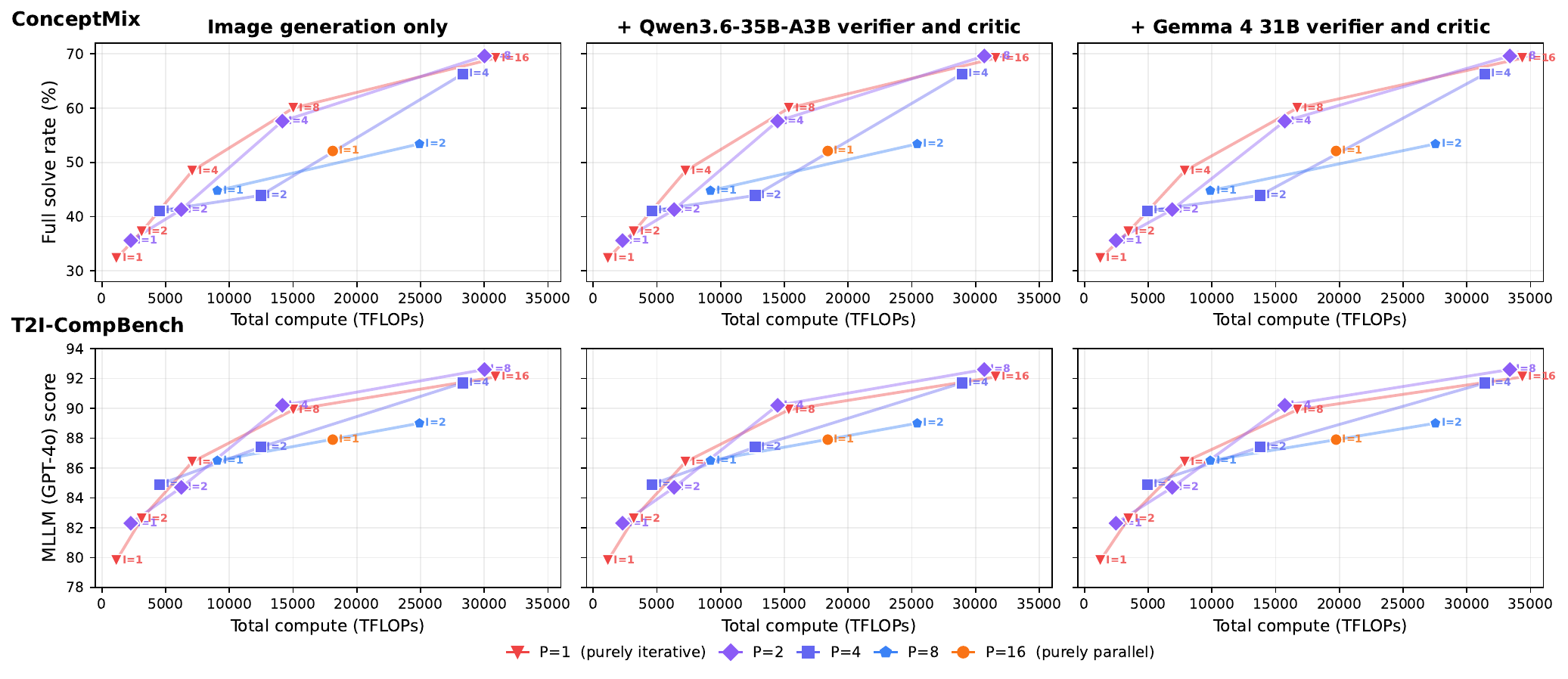}
  \caption{Verifier and critic compute sensitivity for the allocation comparison of Fig.~\ref{fig:pareto-allocation}. Rows show ConceptMix full-solve rate and T2I-CompBench MLLM score; each curve fixes the number of parallel streams $P$ and varies images per stream $I$. Columns keep the original accuracies (GPT-4o in the loop on ConceptMix, Gemini-2.5-Pro on T2I-CompBench) and compare image-generation FLOPs alone with the addition of Qwen3.6-35B-A3B or Gemma~4 31B verifier and critic FLOPs (both roles use the same model). Closed-model FLOPs are unavailable, so these open VLMs, which perform comparably to GPT-4o as in-loop verifier and critic, serve as proxies. With no early stopping, cost is $P C_{\mathrm{T2I}} + P(I-1)C_{\mathrm{I2I}} + PI C_{\mathrm{ver}} + P(I-1)C_{\mathrm{crit}}$.}
  \label{fig:vlm_flop_sensitivity}
\end{figure*}

\paragraph{Verifier and critic FLOPs.} Every generated image is verified once under every strategy, so at a matched visual budget all strategies make the same number of verifier calls; refinement adds one critic call per edit. Exact FLOPs of proprietary models such as GPT-4o and Gemini are unavailable, so we compute verifier and critic FLOPs for capable open VLMs from their architectures and recorded prompt and completion lengths (including thinking tokens), with image tokens projected to 512px (Table~\ref{tab:vlm-flops}). Including them raises the refinement/parallel step-cost ratio only from \(1.752\times\) to \(1.760\)--\(1.790\times\): refinement compute remains dominated by the I2I call. Figure~\ref{fig:vlm_flop_sensitivity} redraws the allocation comparison with these costs added. With Qwen3.6-35B-A3B or Gemma~4 31B costs added, every iterative and hybrid allocation that is Pareto-optimal under image-only accounting remains on the frontier.

\begin{table}[h]
\centering
\small
\setlength{\tabcolsep}{4pt}
\caption{Per-call verifier and critic compute (TFLOPs) for open VLMs and the resulting per-step costs. A parallel candidate is one T2I call plus one verification; a refinement step is one I2I call plus one verification and one critic call.}
\label{tab:vlm-flops}
\begin{tabular}{@{}lccccc@{}}
\toprule
\textbf{In-loop VLM} & \textbf{Verifier} & \textbf{Critic} & \textbf{T2I + verifier} & \textbf{I2I + verifier + critic} & \textbf{Ratio} \\
\midrule
Qwen3.6-35B-A3B   & 18.27  & 26.58  & 1,150.21 & 2,027.57 & 1.763$\times$ \\
GLM-4.6V-106B-A12B & 44.60 & 43.37  & 1,176.53 & 2,070.69 & 1.760$\times$ \\
Gemma~4 31B       & 101.77 & 123.31 & 1,233.70 & 2,207.80 & 1.790$\times$ \\
\midrule
Image only        & --     & --     & 1,131.94 & 1,982.72 & 1.752$\times$ \\
\bottomrule
\end{tabular}
\end{table}

\paragraph{Open VLMs as in-loop critics.} In a separate run, we replace GPT-4o with an open VLM as both verifier and critic. Iterative refinement stays effective: it raises the full-solve rate over parallel sampling by +26.9 points with Qwen3.6-35B-A3B and +33.3 points with Gemma~4 31B, compared with +22.2 points with GPT-4o. This run compares only parallel sampling and iterative refinement, so Fig.~\ref{fig:vlm_flop_sensitivity} keeps the original accuracies and changes only the compute.

\FloatBarrier
\section{Budget $\times$ Complexity}
\label{app:budget-complexity}

Table~\ref{tab:budget-complexity} crosses the two axes of Fig.~\ref{fig:experimental-matrix} on Qwen-Image: prompts are split into simpler ($k{=}1$--$4$) and more complex ($k{=}5$--$7$) groups and evaluated at a low and a high budget. We stratify by the shared complexity $k$ rather than model-specific difficulty bins. At $B{=}4$ the three policies are within about two points of each other in both groups. At $B{=}16$ hybrid is best in both, and its lead over parallel sampling grows with complexity: +8.3 points (95\% CI [1.7, 15.8]) for $k{=}1$--$4$ and +16.7 points ([5.6, 27.8]) for $k{=}5$--$7$.

\begin{table}[h]
\centering
\scriptsize
\setlength{\tabcolsep}{3.5pt}
\caption{Budget $\times$ complexity on ConceptMix (Qwen-Image): full-solve rate (\%) with 95\% prompt-bootstrap CIs, equal-weighted over $k$, scored by Qwen3-VL-30B-A3B. Best per column in bold.}
\label{tab:budget-complexity}
\begin{tabular}{@{}lcccc@{}}
\toprule
\textbf{Policy} & $B{=}4$, $k{=}1$--$4$ & $B{=}16$, $k{=}1$--$4$ & $B{=}4$, $k{=}5$--$7$ & $B{=}16$, $k{=}5$--$7$ \\
\midrule
Parallel  & \textbf{65.4} [54.6, 75.8] & 76.2 [66.7, 85.4] & 45.6 [35.6, 55.6] & 65.6 [55.6, 75.6] \\
Iterative & \textbf{65.4} [54.2, 75.8] & 77.9 [68.3, 87.1] & \textbf{47.8} [37.8, 57.8] & 77.8 [68.9, 85.6] \\
Hybrid    & 63.7 [52.5, 74.6] & \textbf{84.6} [75.8, 92.5] & 46.7 [36.7, 56.7] & \textbf{82.2} [74.4, 90.0] \\
\bottomrule
\end{tabular}
\end{table}

\FloatBarrier
\section{Hybrid Design Configurations}
\label{app:hybrid-designs}

All six designs in Fig.~\ref{fig:hybrid-designs} use Qwen-Image and Qwen-Image-Edit (512$\times$512 output and conditioning), the same in-loop planner, verifier, and critic, the same 200 ConceptMix prompts, and are matched in the number of image-generation calls.

\begin{center}
\begin{minipage}{\linewidth}
\centering
\small
\captionof{table}{Hybrid designs and terminology. ``X outside Y'' names the outer loop first: in P-IR, independent seeds (breadth) each run their own refinement (depth); in DoB, a single refinement trajectory (depth) samples several candidate edits at every step (breadth) and keeps the verifier-preferred one. All designs use the same number of image-generation calls (Fig.~\ref{fig:hybrid-designs}).}
\label{tab:hybrid-terms}
\begin{tabular}{@{}llll@{}}
\toprule
\textbf{Design} & \textbf{Outer loop} & \textbf{Inner loop} & \textbf{Planner} \\
\midrule
P-IR (main text) & parallel seeds & iterative refinement & no \\
P-SS & parallel seeds & step-by-step construction & yes \\
DoB (IR-P) & iterative refinement & best-of-$N$ candidate edits & no \\
SS-P & step-by-step construction & best-of-$N$ candidates per step & yes \\
SS-IR & step-by-step construction & refinement block after each construction step & yes \\
P-SS-IR & parallel seeds & SS-IR trajectory & yes \\
\bottomrule
\end{tabular}
\end{minipage}
\end{center}
\begin{itemize}\setlength\itemsep{0pt}
  \item \textbf{P-IR} (parallel + iterative refinement; the hybrid used in the main text): independent initial seeds, each refined iteratively; selection over all states.
  \item \textbf{P-SS} (parallel + step-by-step): independent constructive trajectories in parallel.
  \item \textbf{DoB} (depth outside breadth): a single iterative-refinement trajectory that samples several candidate edits at each depth, selects the best, and continues from it (breadth inside refinement, IR-P).
  \item \textbf{SS-P} (breadth inside step-by-step construction): a single constructive trajectory over a $B/2$-step plan. The first step samples two T2I images and each later step two edits of the kept image; the verifier-preferred candidate is kept and continued from, without a critic, and the output is the best-verified image over all $B$. At $B{=}4$: two construction steps; at $B{=}16$: eight construction steps.
  \item \textbf{SS-IR} (step-by-step + iterative refinement): each construction step is followed by a block of critic-guided refinements within one trajectory (refinement after every step, not only after the full plan). At $B{=}4$: one trajectory with two construction--refinement blocks; at $B{=}16$: one trajectory with four blocks.
  \item \textbf{P-SS-IR}: several SS-IR trajectories in parallel. At $B{=}4$: two trajectories with one block each; at $B{=}16$: two trajectories with two blocks each.
\end{itemize}
DoB starts from the better of two seeds and, at each of its $B/2{-}1$ refinement steps, samples two candidate edits from the current image with one critic call and keeps the verifier-preferred one. P-SS-IR shares one plan across its two trajectories; at $B{=}16$ each block is one construction step followed by three critic-guided edits.

\FloatBarrier
\section{Error Trajectories of Step-by-Step and Iterative Refinement}
\label{app:trajectory}

\begin{figure}[h]
\centering
\includegraphics[width=\linewidth]{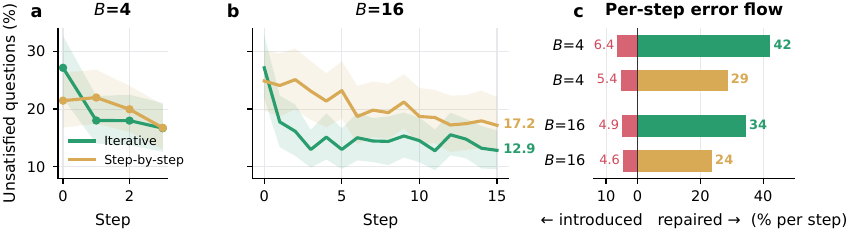}
\caption{Error trajectories for the runs of Table~\ref{tab:trajectory}: unsatisfied questions per step at $B{=}4$ (a) and $B{=}16$ (b), shaded: 95\% CI; (c) per-step repair and introduction rates pooled over all transitions.}
\label{fig:trajectory-full}
\end{figure}

We follow every verification question across consecutive steps. The \emph{repair rate} is the share of previously failed question instances that are satisfied at the next step; the \emph{introduction rate} is the share of previously satisfied instances that fail at the next step; both are computed over all consecutive transitions (Table~\ref{tab:trajectory}, Fig.~\ref{fig:trajectory-full}).

\begin{table}[h]
\centering
\small
\caption{Error dynamics (\%) on ConceptMix prompts (GPT-5.4 planner, GPT-5.4-mini verifier and critic, GPT-5.6-Sol judge), shown in Fig.~\ref{fig:iterative-vs-stepwise}.}
\label{tab:trajectory}
\begin{tabular}{@{}lccccc@{}}
\toprule
\textbf{$B$, method} & \textbf{Initial error} & \textbf{Final error} & \textbf{Change} & \textbf{Repair} & \textbf{Introduction} \\
\midrule
4, step-by-step  & 21.45 & 16.75 & $-$4.70  & 28.67 & 5.38 \\
4, iterative     & 27.14 & 16.69 & $-$10.45 & 42.26 & 6.37 \\
16, step-by-step & 24.86 & 17.19 & $-$7.67  & 23.73 & 4.62 \\
16, iterative    & 27.14 & 12.85 & $-$14.29 & 34.50 & 4.86 \\
\bottomrule
\end{tabular}
\end{table}

Iterative refinement repairs a larger share of existing errors than step-by-step generation at both budgets, while introduction rates are small and similar for both strategies (4.6--6.4\%). Because both strategies keep introducing a small share of new errors at every step, residual errors at high budget are dominated by newly introduced errors rather than by uncorrected initial ones.

\FloatBarrier
\section{Robustness to Naturally Rephrased Prompts}
\label{app:messy}

To test robustness to less standardized, user-like prompts, we rewrite 100 ConceptMix prompts ($k{=}4$--$7$) with an LLM (GPT-5.4) into noisier, conversational phrasing (shorthand, fragments, filler, uneven punctuation, harmless self-corrections) while keeping every compositional constraint. Each strategy is run on every rephrased prompt in two in-loop settings: the in-loop verifier uses either the benchmark questions or questions derived only from the rewritten prompt (by GPT-5-mini). Final outputs are evaluated against the original benchmark questions by GPT-5.6, and Table~\ref{tab:messy} reports the full-solve rate pooled over both settings (200 generations per strategy and budget). Refinement-based policies stay ahead of parallel sampling at both budgets, and the gap widens at $B{=}16$ (57.0\% for hybrid vs.\ 34.5\% for parallel sampling), where parallel sampling gains almost nothing from the extra budget.

\begin{table}[h]
\centering
\small
\caption{Full-solve rate (\%) on rephrased prompts.}
\label{tab:messy}
\begin{tabular}{@{}lcc@{}}
\toprule
\textbf{Strategy} & \textbf{$B{=}4$} & \textbf{$B{=}16$} \\
\midrule
Parallel             & 33.5 & 34.5 \\
Iterative refinement & 43.0 & 50.0 \\
Step-by-step         & 39.0 & 36.5 \\
Hybrid               & 41.0 & 57.0 \\
\bottomrule
\end{tabular}
\end{table}

\begin{tcolorbox}[title={Rephrasing examples}, colback=gray!5, colframe=gray!70, fontupper=\scriptsize]
\textbf{Original:} A woman sits at a table, typing on a red laptop. A black chicken with a glass-like texture stands next to her. A large spider hangs from the ceiling above them. The image has an impressionist style.\\
\textbf{Rephrased:} impressionist style, a woman is sitting at a table. She's typing on a laptop that is red in color; a black chicken w/ a glass-like texture is next to her. Finally, above them, put a large spider hanging from the ceiling.

\medskip
\textbf{Original:} The image in a pop art style features a huge orange with a shiny glass-like texture. Next to it, there are three tiny pieces of sushi that are all white in color. An apple is also present in the composition.\\
\textbf{Rephrased:} Could you make this in a pop art style: a huge orange with a shiny, glass-like texture, and above it---sorry, next to the orange---three tiny pieces of sushi, all white in color. Also include an apple in the composition.
\end{tcolorbox}

{\section{Open Model Stack: Setup, Examples, and Full Traces}
\label{app:open-stack}

\textbf{Setup.} Qwen-Image-2.1-Turbo (8 denoising steps, $1024{\times}1024$) generates and edits; Inkling 2 Mini writes a yes/no checklist from the prompt and acts as planner, verifier, and critic. Each P-SS-IR stream generates construction step~1, applies three critic edits, edits in step~2, and applies three more critic edits (8 images); $B{=}16$ runs two streams from one plan, and larger budgets add a second plan. The verifier answers the whole checklist for every image. The output is the image that passes the most questions among those made after every question can be judged; ties go to the image on which Inkling is most confident (summed log-probability of ``yes'' over the questions). When every check passes, the loop still applies the remaining edits, and the critic then asks to preserve the image.

\textbf{Evaluation.} We report results on all prompts of both benchmarks (800 and 1,080). GenEval2 uses its official Soft-TIFA GM with Qwen3-VL-8B; T2I-CoReBench uses its official checklist evaluation with Qwen3.5-9B, one of its officially supported evaluators (the benchmark paper's main table uses Gemini 2.5 Flash; the official leaderboard reports both, and its Qwen3.5-9B scores for Nano Banana 2 and Pro, 88.2 and 88.3, match our own runs). Proprietary models are averaged over their samples per prompt. We run GPT-Image-2.6 (flare) at the API's default automatic quality, which chose xhigh, max, or high per image (xhigh for 56\% of GenEval2 and 63\% of T2I-CoReBench images, max for 0\% and 20\%, high for 44\% and 17\%). Both benchmarks score prompt adherence; we do not compare aesthetics. Cost per prompt for our stack is A6000 GPU time for image generation and Inkling, from the measured throughput of our servers at full load (no idle time; Table~\ref{tab:open-stack}, bottom): 9.1 GPU-s per Turbo image (most are edits) and, for Inkling, its tokens per prompt divided by the token throughput of one A6000 serving 64 concurrent searches. We price this at \$0.65 per GPU-hour: the mean on-demand price of an RTX A6000 on Vast.ai (median of 10 live offers, \$0.49), RunPod (\$0.33 Community Cloud, \$0.69 Secure Cloud), and Lambda (\$1.09) on December 7, 2026.\footnote{\url{https://vast.ai/pricing}, \url{https://www.runpod.io/pricing}, \url{https://lambda.com/service/gpu-cloud/pricing}.} For GPT-Image-2.6 it is our measured API charge, and for Nano Banana the list price of a 1K image. Table~\ref{tab:open-stack} lists the numbers behind Fig.~\ref{fig:open-stack-cost}.

\begin{table}[h]
\centering
\small
\setlength{\tabcolsep}{4pt}
\begin{minipage}[t]{0.49\linewidth}
\centering
\textbf{GenEval2 (800 prompts)}\\[2pt]
\begin{tabular}{@{}lrr@{}}
\toprule
Method & \$/prompt & GM \\
\midrule
Qwen-Image-2.1-Turbo, 1 image & 0.002 & 9.1 \\
\quad + P-SS-IR, $B{=}8$ & 0.017 & 74.4 \\
\quad + P-SS-IR, $B{=}16$ & 0.033 & 79.7 \\
\quad + P-SS-IR, $B{=}24$ & 0.049 & \textbf{82.5} \\
\quad + P-SS-IR, $B{=}32$ & 0.066 & 82.4 \\
\midrule
GPT-Image-2.6 (flare) & 0.076 & 80.2 \\
\midrule
GPT Image 2$^\dagger$ & -- & 81.0 \\
Qwen-Image 3.0$^\dagger$ & -- & 76.0 \\
Seedream 5.0 Pro$^\dagger$ & -- & 68.0 \\
Nano Banana Pro$^\dagger$ & -- & 59.0 \\
\bottomrule
\end{tabular}
\end{minipage}
\hfill
\begin{minipage}[t]{0.49\linewidth}
\centering
\textbf{T2I-CoReBench (1,080 prompts)}\\[2pt]
\begin{tabular}{@{}lrr@{}}
\toprule
Method & \$/prompt & Score \\
\midrule
Qwen-Image-2.1-Turbo, 1 image & 0.002 & 63.8 \\
\quad + P-SS-IR, $B{=}8$ & 0.020 & 87.2 \\
\quad + P-SS-IR, $B{=}16$ & 0.039 & 87.9 \\
\midrule
GPT-Image-2.6 (flare)$^\ddagger$ & 0.111 & 82.3 \\
Nano Banana 2 & 0.067 & 88.2 \\
Nano Banana Pro & 0.134 & 88.2 \\
\midrule
GPT-Image-1.5$^\S$ & -- & 82.1 \\
Seedream 4.5$^\S$ & -- & 81.0 \\
Imagen 4 Ultra$^\S$ & -- & 79.5 \\
\bottomrule
\end{tabular}
\end{minipage}
\vspace{6pt}
\begin{tabular}{@{}lrrrrrrr@{}}
\toprule
A6000 GPU-s per prompt, $B{=}8$ & Turbo (8 images) & Planner & Verifier & Critic & Checklist & Total & \$/prompt \\
\midrule
GenEval2 & 73 & 0.8 & 11.8 & 5.8 & 1 & 92 & 0.017 \\
T2I-CoReBench & 73 & 1.6 & 21.9 & 10.8 & 3 & 110 & 0.020 \\
\bottomrule
\end{tabular}
\vspace{2pt}
\caption{Scores and cost per prompt behind Fig.~\ref{fig:open-stack-cost}. Bottom: where our GPU time per prompt goes, measured at full load on one RTX A6000; Inkling's time is split over its roles by their share of its tokens. $B{=}16$ runs a second, equal stream, so it costs about twice as much. $^\dagger$Reported by \citet{nvidia2026nemotronvc} (collected from official reports); not run by us. $^\S$From the official T2I-CoReBench leaderboard~\citep{li2026easier} with the same Qwen3.5-9B evaluator; not run by us. $^\ddagger$Averaged over the 1,075 prompts with a flare image; the API's safety filter refused the others.}
\label{tab:open-stack}
\end{table}

\begin{table}[h]
\centering
\small
\setlength{\tabcolsep}{4pt}
\begin{tabular}{@{}lrlrl@{}}
\toprule
& \multicolumn{2}{c}{GenEval2 (240 prompts)} & \multicolumn{2}{c}{T2I-CoReBench (239 prompts)} \\
\cmidrule(lr){2-3}\cmidrule(l){4-5}
Strategy ($B{=}16$) & GM & vs.\ P-SS-IR [95\% CI] & Score & vs.\ P-SS-IR [95\% CI] \\
\midrule
1 image & 8.8 & $-75.0$ [$-79.0$, $-70.7$] & 63.0 & $-24.1$ [$-27.3$, $-20.8$] \\
P only (16 samples) & 28.4 & $-55.4$ [$-60.5$, $-50.1$] & 68.2 & $-18.9$ [$-22.1$, $-15.8$] \\
IR only (1 image + 15 edits) & 73.7 & $-10.0$ [$-14.1$, $-5.8$] & 85.4 & $-1.7$ [$-3.2$, $-0.1$] \\
SS only (16-step plan) & 43.2 & $-40.6$ [$-45.9$, $-35.1$] & 74.9 & $-12.2$ [$-14.9$, $-9.7$] \\
P-IR ($2{\times}8$) & 75.1 & $-8.6$ [$-12.5$, $-4.9$] & 87.5 & $+0.3$ [$-1.4$, $+2.0$] \\
P-SS ($8{\times}2$ steps) & 64.9 & $-18.8$ [$-23.6$, $-14.0$] & 80.3 & $-6.8$ [$-9.0$, $-4.7$] \\
SS-IR (2 steps, $1{+}7$ edits) & 75.7 & $-8.1$ [$-11.8$, $-4.5$] & 86.0 & $-1.1$ [$-2.9$, $+0.7$] \\
\midrule
P-SS-IR ($2{\times}2$ steps, $1{+}3$ edits) & \textbf{83.8} & -- & \textbf{87.1} & -- \\
\bottomrule
\end{tabular}
\caption{Component ablation of P-SS-IR at $B{=}16$ on balanced 240-prompt subsets, with paired 95\% bootstrap intervals over prompts. P: parallel samples; SS: step-by-step construction; IR: critic-guided edits.}
\label{tab:open-stack-abl}
\end{table}

\textbf{Base model.} To check that the low single-image scores are not a side effect of few-step distillation, we run the same search with the non-distilled Qwen-Image-2.1 (40 steps) as generator. With one image, it scores 61.9 on a random 200-prompt subset of T2I-CoReBench balanced across its 12 dimensions (Turbo: 62.9). With P-SS-IR at $B{=}16$, it scores 87.7 on 570 T2I-CoReBench prompts balanced across the dimensions (Turbo: 86.9) and 79.0 on 576 GenEval2 prompts balanced across atom counts (Turbo: 81.2).

\textbf{Component ablation.} Table~\ref{tab:open-stack-abl} removes components of P-SS-IR at the same budget ($B{=}16$, same models, settings, and seeds) on balanced 240-prompt subsets: 30 prompts per atom count on GenEval2 and 20 per dimension on T2I-CoReBench (239 with every strategy complete). Fig.~\ref{fig:open-stack-cost}a--b plots the two single-strategy rows, P only and IR only. Their cost per prompt is close to P-SS-IR's, since every row uses 16 images.

\textbf{GPU time on an H200.} We also ran the same search with each model on one H200, on 32 prompts per benchmark (we price only A6000 time). Turbo takes 3.8~s per image and Inkling about 26 and 13~GPU-s per T2I-CoReBench and GenEval2 prompt at $B{=}16$, so a $B{=}8$ prompt takes about 45 and 37~GPU-s, compared with 110 and 92 on an A6000 (Table~\ref{tab:open-stack}, bottom).

\textbf{Examples.} Fig.~\ref{fig:open-stack-qual} shows the key steps of the search on five prompts. On the logical prompt, the planner works out the order and state of the four candles before any image is drawn; on the office desk, it derives the number of paper clips from the number of pens, and the critic fixes the pen layout in one edit; on the farmyard, the critic adds the missing wings over successive edits. Figs.~\ref{fig:open-stack-trace-1}--\ref{fig:open-stack-trace-5} then show every image of each search, with the checklist, the plan, and a one-line summary of every critic edit request.

\begin{figure}[h]
\centering
\includegraphics[width=\linewidth]{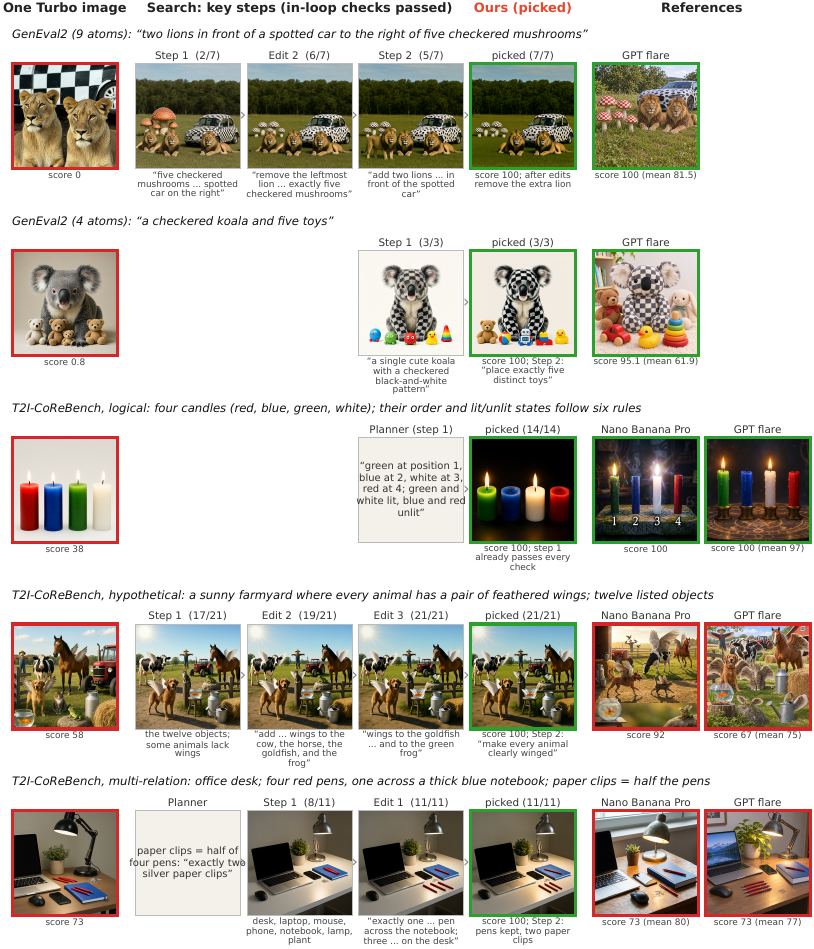}
\caption{\textbf{Key steps of the search on five prompts.} Scores are the official scores of the image shown (mean over samples in parentheses); green frames meet every official question.}
\label{fig:open-stack-qual}
\end{figure}
\clearpage
\begin{figure}[!t]
\color{black}
\centering
\includegraphics[width=\linewidth]{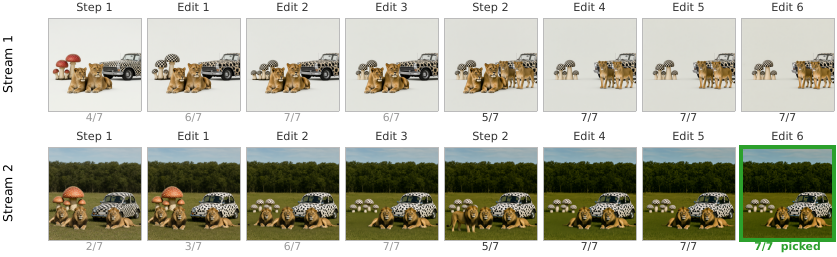}
\caption{Full $B{=}16$ search for row 1 of Fig.~\ref{fig:open-stack-qual} (GenEval2, 9 atoms): checklist questions passed under each image (grey: not yet a candidate); the pick is framed in green.}
\label{fig:open-stack-trace-1}
\end{figure}

\begin{tcolorbox}[enhanced, breakable=false, colback=white, colframe=black!35, colbacktitle=black!70, coltitle=white, boxrule=0.5pt, arc=2pt, left=6pt, right=6pt, top=4pt, bottom=4pt, fonttitle=\bfseries\small, title={(1) GenEval2, 9 atoms}]
\footnotesize\color{black}
\textbf{Prompt.} two lions in front of a spotted car to the right of five checkered mushrooms\par\medskip
\begin{minipage}[t]{0.55\linewidth}
\textbf{Checklist written by Inkling (7 questions).}
\begin{enumerate}[nosep,leftmargin=*,label=Q\arabic*.]
\item Are there exactly two lions?
\item Are there exactly five mushrooms?
\item Are the mushrooms checkered?
\item Is there exactly one car?
\item Is the car spotted?
\item Are both lions positioned in front of the car?
\item Is the car positioned to the right of the mushrooms?
\end{enumerate}
\end{minipage}\hfill
\begin{minipage}[t]{0.42\linewidth}
\raggedright\textbf{Plan.}
\begin{enumerate}[nosep,leftmargin=*,label=Step \arabic*:]
\item Wide scene with five checkered mushrooms grouped on the left side and a single spotted car placed on the right side, with clear space in front of the car for foreground figures.
\item Add two lions standing in the foreground directly in front of the spotted car, preserving the five checkered mushrooms on the left and the car on the right.
\end{enumerate}
\end{minipage}\par\medskip
\textbf{Critic edit requests} (summarized; checks passed after each edit in brackets).\par\smallskip
\begin{tabular}{@{}l>{\raggedright\arraybackslash}p{0.43\linewidth}>{\raggedright\arraybackslash}p{0.43\linewidth}@{}}
\toprule
& \textbf{Stream 1} & \textbf{Stream 2} \\
\midrule
Edit 1 & [6/7] Make the mushrooms checkered and add a fifth; make the car spotted & [3/7] Make the car spotted; remove one of the three lions \\
Edit 2 & [7/7] Add one checkered mushroom so there are exactly five & [6/7] Remove the leftmost lion; make the five mushrooms checkered \\
Edit 3 & [6/7] \emph{no change} & [7/7] Remove the leftover third lion and fill in the grass \\
Edit 4 & [7/7] Remove two extra reclining lions; add a fifth mushroom & [7/7] Remove a remaining standing lion; keep the two lying lions \\
Edit 5 & [7/7] \emph{no change} & [7/7] Remove a small dark artifact near a lion's tail \\
Edit 6 & [7/7] \emph{no change} & [7/7] \emph{no change} \textbf{(picked)} \\
\bottomrule
\end{tabular}
\end{tcolorbox}
\clearpage
\begin{figure}[!t]
\color{black}
\centering
\includegraphics[width=\linewidth]{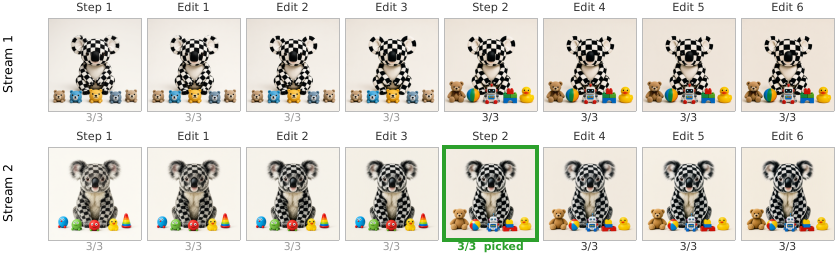}
\caption{Full $B{=}16$ search for row 2 of Fig.~\ref{fig:open-stack-qual} (GenEval2, 4 atoms): checklist questions passed under each image (grey: not yet a candidate); the pick is framed in green.}
\label{fig:open-stack-trace-2}
\end{figure}

\begin{tcolorbox}[enhanced, breakable=false, colback=white, colframe=black!35, colbacktitle=black!70, coltitle=white, boxrule=0.5pt, arc=2pt, left=6pt, right=6pt, top=4pt, bottom=4pt, fonttitle=\bfseries\small, title={(2) GenEval2, 4 atoms}]
\footnotesize\color{black}
\textbf{Prompt.} a checkered koala and five toys\par\medskip
\begin{minipage}[t]{0.55\linewidth}
\textbf{Checklist written by Inkling (3 questions).}
\begin{enumerate}[nosep,leftmargin=*,label=Q\arabic*.]
\item Is there exactly one koala?
\item Is the koala checkered?
\item Are there exactly five toys?
\end{enumerate}
\end{minipage}\hfill
\begin{minipage}[t]{0.42\linewidth}
\raggedright\textbf{Plan.}
\begin{enumerate}[nosep,leftmargin=*,label=Step \arabic*:]
\item A single cute koala with a checkered black-and-white pattern, sitting centered on a plain light background.
\item Keep the same checkered koala centered and place exactly five distinct toys around it: a teddy bear, a ball, a robot, building blocks, and a rubber duck.
\end{enumerate}
\end{minipage}\par\medskip
\textbf{Critic edit requests} (summarized; checks passed after each edit in brackets).\par\smallskip
\begin{tabular}{@{}l>{\raggedright\arraybackslash}p{0.43\linewidth}>{\raggedright\arraybackslash}p{0.43\linewidth}@{}}
\toprule
& \textbf{Stream 1} & \textbf{Stream 2} \\
\midrule
Edit 1 & [3/3] Sharpen the koala's checkered pattern; keep the five toys & [3/3] Sharpen the checkered fur on the ears and arms \\
Edit 2 & [3/3] Make the checkered squares larger and evenly aligned & [3/3] Even out the checkered contrast on the head and arms \\
Edit 3 & [3/3] Straighten the checkered grid; smooth the plush edges & [3/3] Make the checkered fur slightly crisper \\
Edit 4 & [3/3] Same refinement; remove frayed threads & [3/3] Make the checkered fur slightly crisper \\
Edit 5 & [3/3] Same refinement of the checkered pattern & [3/3] \emph{no change} \\
Edit 6 & [3/3] \emph{no change} & [3/3] \emph{no change} \\
\bottomrule
\end{tabular}
\par\smallskip The pick is the Stream 2 image after Step 2.
\end{tcolorbox}
\clearpage
\begin{figure}[!t]
\color{black}
\centering
\includegraphics[width=\linewidth]{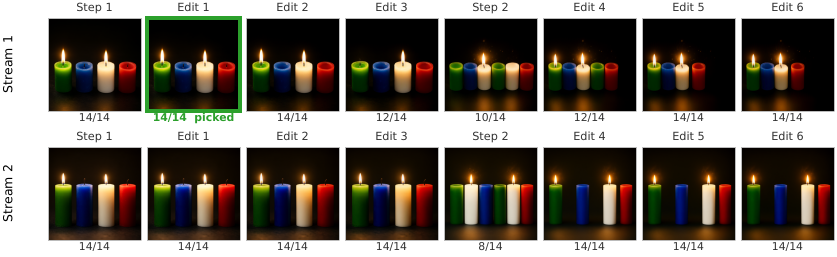}
\caption{Full $B{=}16$ search for row 3 of Fig.~\ref{fig:open-stack-qual} (T2I-CoReBench, logical reasoning): checklist questions passed under each image (grey: not yet a candidate); the pick is framed in green.}
\label{fig:open-stack-trace-3}
\end{figure}

\begin{tcolorbox}[enhanced, breakable=false, colback=white, colframe=black!35, colbacktitle=black!70, coltitle=white, boxrule=0.5pt, arc=2pt, left=6pt, right=6pt, top=4pt, bottom=4pt, fonttitle=\bfseries\small, title={(3) T2I-CoReBench, logical reasoning}]
\footnotesize\color{black}
\textbf{Prompt.} Create an image of four magical candles in a row from left (pos 1) to right (pos 4). Each candle is made of a different colored wax: Red, Blue, Green, or White. Initially, all candles are unlit. A magical ritual was performed, and their final state (lit or unlit) is determined by these rules: 1. The White candle is always lit. 2. A candle becomes lit if it is next to the Blue candle and the Blue candle's final state is unlit. 3. The Red candle is never lit. 4. The Green candle is at the far-left end (position 1). 5. The White candle is immediately to the right of the Blue candle. 6. The Red candle is at one of the ends.\par\medskip
\begin{minipage}[t]{0.55\linewidth}
\textbf{Checklist written by Inkling (14 questions).}
\begin{enumerate}[nosep,leftmargin=*,label=Q\arabic*.]
\item Are there exactly four candles?
\item Are the four candles arranged in a single horizontal row from left to right?
\item Is the leftmost candle (position 1) green?
\item Is the candle at position 2 blue?
\item Is the candle at position 3 white?
\item Is the rightmost candle (position 4) red?
\item Is the green candle at the far-left end (position 1)?
\item Is the white candle immediately to the right of the blue candle?
\item Is the red candle at an end (the far-right end)?
\item Is the green candle lit with a flame?
\item Is the blue candle unlit with no flame?
\item Is the white candle lit with a flame?
\item Is the red candle unlit with no flame?
\item Are exactly two candles lit (the green and the white)?
\end{enumerate}
\end{minipage}\hfill
\begin{minipage}[t]{0.42\linewidth}
\raggedright\textbf{Plan.}
\begin{enumerate}[nosep,leftmargin=*,label=Step \arabic*:]
\item A single horizontal row of exactly four magical candles on a dark mystical surface, left to right: a green candle at position 1, a blue candle at position 2, a white candle at position 3, and a red candle at position 4; the green candle and white candle are lit with bright flames, while the blue and red candles are unlit with no flames, with a soft magical glow around the lit candles.
\item Refine the completed scene: keep the four candles in the same left-to-right order and state, sharpen the two flame shapes and warm amber halos, add faint sparkles and wisps, and preserve the unlit blue and red candles with no flames.
\end{enumerate}
\end{minipage}\par\medskip
\textbf{Critic edit requests} (summarized; checks passed after each edit in brackets).\par\smallskip
\begin{tabular}{@{}l>{\raggedright\arraybackslash}p{0.43\linewidth}>{\raggedright\arraybackslash}p{0.43\linewidth}@{}}
\toprule
& \textbf{Stream 1} & \textbf{Stream 2} \\
\midrule
Edit 1 & [14/14] \emph{no change} \textbf{(picked)} & [14/14] \emph{no change} \\
Edit 2 & [14/14] \emph{no change} & [14/14] Subtle polish of the flames and glow \\
Edit 3 & [12/14] \emph{no change} & [14/14] Soften the glow of the green and white flames \\
Edit 4 & [12/14] Remove an extra green and an extra white candle; light the green candle & [14/14] Remove two duplicate candles; re-space the remaining four \\
Edit 5 & [14/14] Remove an extra green candle; move the red candle to position 4 & [14/14] \emph{no change} \\
Edit 6 & [14/14] \emph{no change} & [14/14] \emph{no change} \\
\bottomrule
\end{tabular}
\end{tcolorbox}
\clearpage
\begin{figure}[!t]
\color{black}
\centering
\includegraphics[width=\linewidth]{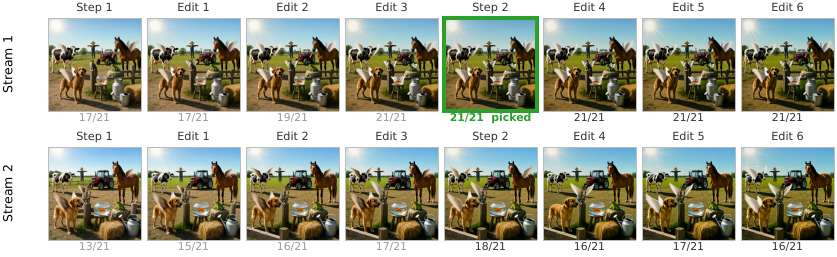}
\caption{Full $B{=}16$ search for row 4 of Fig.~\ref{fig:open-stack-qual} (T2I-CoReBench, hypothetical reasoning): checklist questions passed under each image (grey: not yet a candidate); the pick is framed in green.}
\label{fig:open-stack-trace-4}
\end{figure}

\begin{tcolorbox}[enhanced, breakable=false, colback=white, colframe=black!35, colbacktitle=black!70, coltitle=white, boxrule=0.5pt, arc=2pt, left=6pt, right=6pt, top=4pt, bottom=4pt, fonttitle=\bfseries\small, title={(4) T2I-CoReBench, hypothetical reasoning}]
\footnotesize\color{black}
\textbf{Prompt.} Illustrate a sunny farmyard scene in detailed realism. A universal law here states that every animal possesses a pair of feathered wings. Include: 1) a brown dog, 2) a striped cat, 3) a black-and-white cow, 4) a chestnut horse, 5) a goldfish in a glass bowl, 6) a green frog on a rock, 7) a scarecrow in the field, 8) a red tractor, 9) a wooden fence section, 10) a metal milk can, 11) a bale of hay, and 12) a watering can. Show everything clearly.\par\medskip
\begin{minipage}[t]{0.55\linewidth}
\textbf{Checklist written by Inkling (21 questions).}
\begin{enumerate}[nosep,leftmargin=*,label=Q\arabic*.]
\item Is the scene a sunny farmyard with bright daylight?
\item Is there exactly one brown dog?
\item Does the dog have a pair of feathered wings?
\item Is there exactly one striped cat?
\item Does the cat have a pair of feathered wings?
\item Is there exactly one black-and-white cow?
\item Does the cow have a pair of feathered wings?
\item Is there exactly one chestnut horse?
\item Does the horse have a pair of feathered wings?
\item Is there exactly one goldfish in a glass bowl?
\item Does the goldfish have a pair of feathered wings?
\item Is there exactly one green frog?
\item Is the frog sitting on a rock?
\item Does the frog have a pair of feathered wings?
\item Is there exactly one scarecrow standing in the field?
\item Is there exactly one red tractor?
\item Is there exactly one wooden fence section?
\item Is there exactly one metal milk can?
\item Is there exactly one bale of hay?
\item Is there exactly one watering can?
\item Are all twelve items clearly visible?
\end{enumerate}
\end{minipage}\hfill
\begin{minipage}[t]{0.42\linewidth}
\raggedright\textbf{Plan.}
\begin{enumerate}[nosep,leftmargin=*,label=Step \arabic*:]
\item A detailed realistic sunny farmyard with bright blue daylight and soft sun glare: green pasture and dirt yard; one brown dog standing in the foreground, one striped cat sitting on a wooden post, one black-and-white cow standing at left, one chestnut horse standing at right, one orange goldfish in a clear glass bowl on a small stool, one green frog sitting on a rock, one scarecrow standing in the field, one red tractor, one wooden fence section, one metal milk can, one bale of hay, and one watering can, all arranged with clear spacing.
\item Keep the exact same sunny farmyard composition and make every animal clearly winged: add a neat pair of feathered wings to the brown dog, the striped cat, the black-and-white cow, the chestnut horse, the goldfish inside its glass bowl, and the green frog on the rock; sharpen details and lighting so all twelve items remain crisp and fully visible.
\end{enumerate}
\end{minipage}\par\medskip
\textbf{Critic edit requests} (summarized; checks passed after each edit in brackets).\par\smallskip
\begin{tabular}{@{}l>{\raggedright\arraybackslash}p{0.43\linewidth}>{\raggedright\arraybackslash}p{0.43\linewidth}@{}}
\toprule
& \textbf{Stream 1} & \textbf{Stream 2} \\
\midrule
Edit 1 & [17/21] Add wings to the cat, goldfish, and frog; keep a single fence section & [15/21] Add wings to the cat, cow, horse, goldfish, and frog; one fence; add a milk can \\
Edit 2 & [19/21] Add wings to the cow, horse, goldfish, and frog & [16/21] Add wings to the cow, goldfish, and frog; one fence section; add a milk can \\
Edit 3 & [21/21] Add wings to the goldfish and frog & [17/21] Add wings to the cat, goldfish, and frog; add a milk can \\
Edit 4 & [21/21] \emph{no change} & [16/21] Add wings to the cat, goldfish, and frog \\
Edit 5 & [21/21] \emph{no change} & [17/21] Add wings to the dog, cow, horse, goldfish, and frog \\
Edit 6 & [21/21] \emph{no change} & [16/21] Add wings to the cow, horse, goldfish, and frog \\
\bottomrule
\end{tabular}
\par\smallskip The pick is the Stream 1 image after Step 2.
\end{tcolorbox}
\clearpage
\begin{figure}[!t]
\color{black}
\centering
\includegraphics[width=\linewidth]{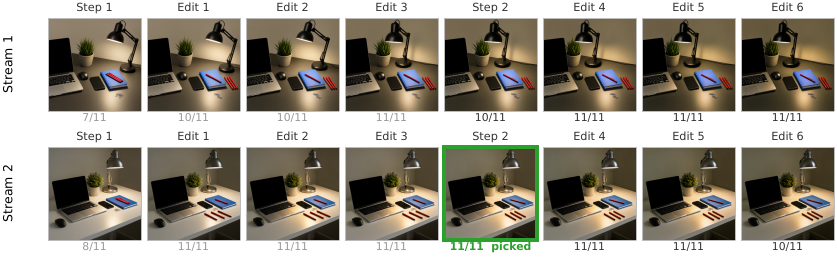}
\caption{Full $B{=}16$ search for row 5 of Fig.~\ref{fig:open-stack-qual} (T2I-CoReBench, multi-relation): checklist questions passed under each image (grey: not yet a candidate); the pick is framed in green.}
\label{fig:open-stack-trace-5}
\end{figure}

\begin{tcolorbox}[enhanced, breakable=false, colback=white, colframe=black!35, colbacktitle=black!70, coltitle=white, boxrule=0.5pt, arc=2pt, left=6pt, right=6pt, top=4pt, bottom=4pt, fonttitle=\bfseries\small, title={(5) T2I-CoReBench, multi-relation}]
\footnotesize\color{black}
\textbf{Prompt.} An office desk setup with a silver laptop next to a black mouse. The desk lamp is an older model with visible scratches, while the silver laptop is modern and sleek. On the desk are four red pens and a blue notebook, with one pen lying across the notebook. The blue notebook is noticeably thicker than the slim smartphone. There is also a small pile of paper clips on the desk, and their number is half the number of pens. Next to the laptop is a potted plant, and behind the plant is the desk lamp. The smartphone is between the laptop and the blue notebook. The lamp is shining onto the notebook.\par\medskip
\begin{minipage}[t]{0.55\linewidth}
\textbf{Checklist written by Inkling (11 questions).}
\begin{enumerate}[nosep,leftmargin=*,label=Q\arabic*.]
\item Is there exactly one silver laptop?
\item Is the laptop modern and sleek?
\item Is there exactly one black mouse, placed next to the laptop?
\item Is there exactly one slim smartphone, placed between the laptop and the blue notebook?
\item Is there exactly one blue notebook, noticeably thicker than the slim smartphone?
\item Are there exactly four red pens on the desk?
\item Is exactly one red pen lying across the blue notebook?
\item Is there exactly one potted plant next to the laptop?
\item Is there exactly one older-model desk lamp with visible scratches, placed behind the potted plant?
\item Is the desk lamp shining onto the blue notebook?
\item Is there a small pile of paper clips, with exactly two clips (half the number of pens)?
\end{enumerate}
\end{minipage}\hfill
\begin{minipage}[t]{0.42\linewidth}
\raggedright\textbf{Plan.}
\begin{enumerate}[nosep,leftmargin=*,label=Step \arabic*:]
\item A slightly elevated view of a clean office desk: a slim silver modern laptop with thin bezels at left-center, a small black mouse immediately beside it, a thin black smartphone in a gap between the laptop and a visibly thick blue notebook at right, a small potted green plant next to the laptop with an older scratched desk lamp behind it, a warm lamp beam directed onto the notebook, and a tiny pile of exactly two silver paper clips near the notebook, with open desk space around the notebook for pens.
\item Keep the same desk arrangement unchanged and add four red pens: three lying neatly on the desk and exactly one red pen lying across the thick blue notebook, with the lamp light still shining on the notebook and the two paper clips beside it.
\end{enumerate}
\end{minipage}\par\medskip
\textbf{Critic edit requests} (summarized; checks passed after each edit in brackets).\par\smallskip
\begin{tabular}{@{}l>{\raggedright\arraybackslash}p{0.43\linewidth}>{\raggedright\arraybackslash}p{0.43\linewidth}@{}}
\toprule
& \textbf{Stream 1} & \textbf{Stream 2} \\
\midrule
Edit 1 & [10/11] Four red pens, one across the notebook; two paper clips; scratch the lamp & [11/11] One pen across the notebook, three on the desk; exactly two paper clips \\
Edit 2 & [10/11] Move the lamp behind the plant; make its scratches visible & [11/11] Move the mouse closer to the laptop; strengthen the lamp glow on the notebook \\
Edit 3 & [11/11] Move the lamp behind the plant, aimed at the notebook & [11/11] Refine toward the full prompt (the critic restates it) \\
Edit 4 & [11/11] Same: lamp directly behind the plant, beam on the notebook & [11/11] \emph{no change} \\
Edit 5 & [11/11] \emph{no change} & [11/11] \emph{no change} \\
Edit 6 & [11/11] \emph{no change} & [10/11] \emph{no change} \\
\bottomrule
\end{tabular}
\par\smallskip The pick is the Stream 2 image after Step 2.
\end{tcolorbox}
\clearpage

\par}

\end{document}